\documentclass[conference]{IEEEtran}
\usepackage{times}
\IEEEoverridecommandlockouts
\usepackage[numbers]{natbib}
\usepackage{multicol}
\usepackage{amsmath,amssymb}
\usepackage{graphicx}
\usepackage{xcolor}
\usepackage{tabularx}
\usepackage[bookmarks=true,hidelinks]{hyperref}
\usepackage{booktabs}
\usepackage{capt-of}
\usepackage{pgfplots}
\usepackage{placeins}

\pgfplotsset{compat=1.17}

\definecolor{appInk}{HTML}{243C50}
\definecolor{appBlue}{HTML}{376C86}
\definecolor{appLight}{HTML}{DCE6EB}
\definecolor{appGray}{HTML}{788995}
\definecolor{appGold}{HTML}{B17C48}
\definecolor{appGrid}{HTML}{E1E5E8}
\definecolor{appCellZero}{HTML}{F1F3F4}
\definecolor{appCellOne}{HTML}{D4E3E9}
\definecolor{appCellTwo}{HTML}{9BBCCB}
\definecolor{appCellThree}{HTML}{5689A1}
\definecolor{appCellFour}{HTML}{254E65}
\pgfplotsset{app plot/.style={
    font=\footnotesize,
    axis lines=left, axis line style={-,black!65,line width=0.45pt},
    tick style={black!65,line width=0.4pt},
    tick align=outside, tick label style={font=\footnotesize},
    label style={font=\footnotesize}, title style={font=\footnotesize},
    grid style={appGrid,line width=0.35pt},
    legend style={font=\footnotesize,draw=none,fill=none},
    every axis plot/.append style={line width=0.8pt},
    scaled ticks=false,
}}

\hypersetup{
  pdfauthor={Yijie Liao, Tianrun Huang, Siheng Wang, Xin Fei,
  Miaomiao Dai, Yuner Zhang, Zeyu Xiao, Yiwen Hou,
  Zixuan Liu, Chongkai Gao, Lin Shao},
  pdftitle={DexRUA-Zero: Spanning Dexterous Manipulation via Agent-Explored Skill Bases for Zero-Shot Generalization},
  pdfsubject={Robotics and Dexterous Manipulation},
  pdfkeywords={Dexterous Manipulation, Agentic Robotics,
  Skill Basis, Zero-Shot Generalization}
}

\begin{document}

\title{DexRUA-Zero: Spanning Dexterous Manipulation via Agent-Explored Skill Bases for Zero-Shot Generalization}

\author{
\IEEEauthorblockN{
Yijie Liao$^{1}$,
Tianrun Huang$^{1}$,
Siheng Wang$^{2}$,
Xin Fei$^{1}$,
Miaomiao Dai$^{3}$,\\
Yuner Zhang$^{4}$,
Zeyu Xiao$^{1}$,
Yiwen Hou$^{1}$,
Zixuan Liu$^{1}$,
Chongkai Gao$^{1,5}$,
Lin Shao$^{1,*}$
}
\vspace{4pt}
\IEEEauthorblockA{
\href{https://dexrua-zero.github.io/}
{\textcolor{appBlue}{\texttt{https://dexrua-zero.github.io/}}}
}
\thanks{$^{1}$School of Computing, National University of Singapore.}
\thanks{$^{2}$RoboScience.}
\thanks{$^{3}$GRASP Laboratory, University of Pennsylvania.}
\thanks{$^{4}$Robotics Institute, Carnegie Mellon University.}
\thanks{$^{5}$Stanford University.}
\thanks{$^{*}$Corresponding author: Lin Shao
(\texttt{shaol@comp.nus.edu.sg}).}
}
\maketitle

\maketitle

\begin{abstract}
Dexterous manipulation requires extensive physical exploration to resolve
contact, collision, and force constraints. Yet semantically diverse tasks
often share the same underlying physical transitions. We present
\textbf{DexRUA-Zero}, an agentic framework that exploits this structure to
build a compact basis of reusable physical skills. The framework discovers
recurring physical specifications from task descriptions and compiles core
transitions into white-box programs through physical exploration on
independently synthesized simulation assets. Functional contact skeletons
structure this exploration and preserve interaction strategies across
robot embodiments. At deployment, a vision-language agent grounds tasks,
plans skill sequences, and invokes frozen programs and tools without
task-specific training or program synthesis. Analysis of over ten thousand
task descriptions reveals a diminishing rate of new skill discovery under
a canonical physical taxonomy. Across four simulation benchmarks, the
agent achieves zero-shot generalization using only four to eleven distinct
skills per benchmark. The shared basis reduces repeated physical
exploration and transfers to real hardware without skill modifications.
These findings support a physical narrow waist between diverse semantic
tasks and high-dimensional dexterous execution, providing a foundation for
cumulative physical knowledge acquisition.
\end{abstract}

\begin{figure}[!t]
    \centering
    \includegraphics[width=\columnwidth]{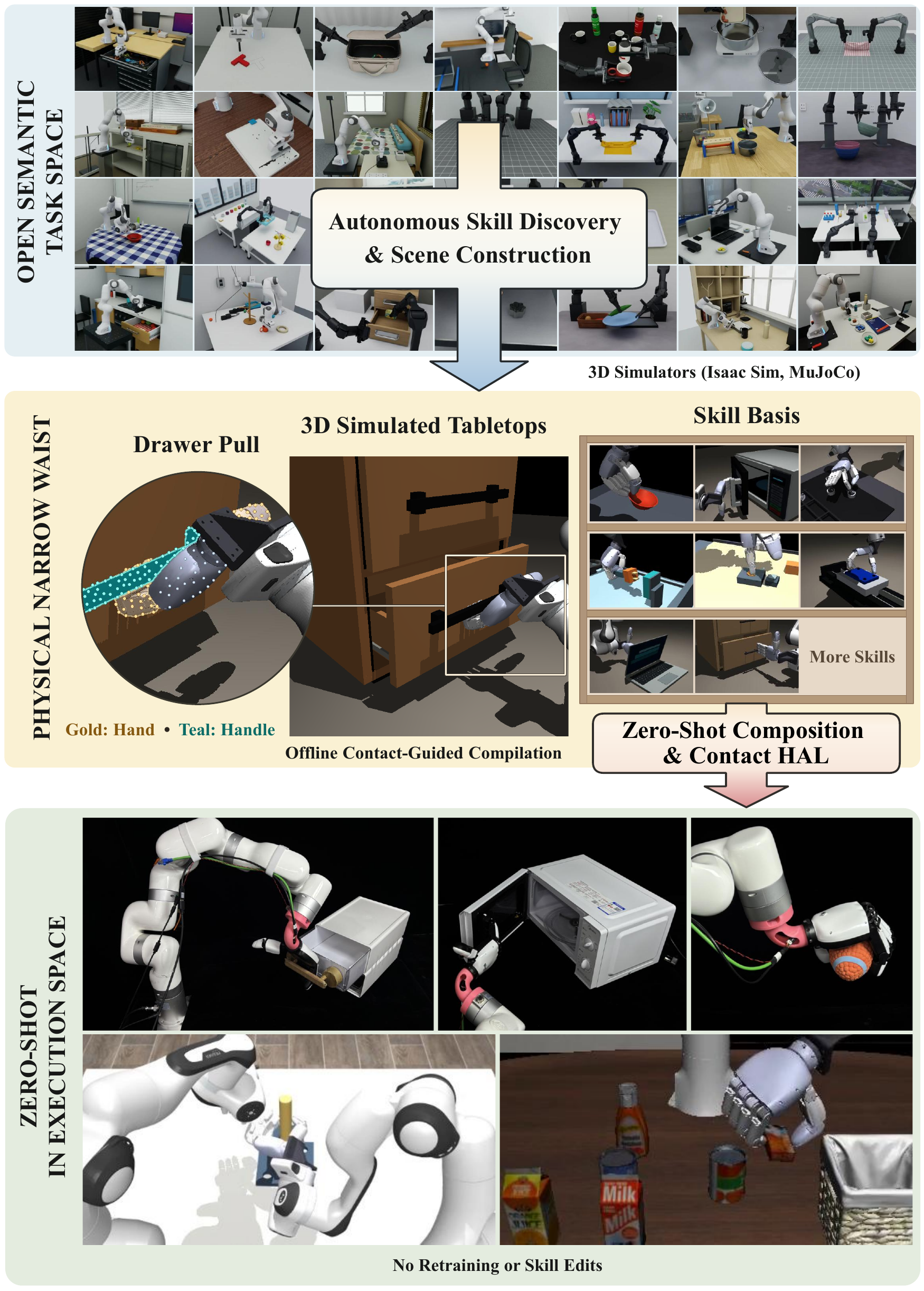}
    \caption{The physical narrow waist of DexRUA-Zero. A compact basis of
    compiled physical skills connects open-ended semantic tasks to
    cross-embodiment dexterous execution.}
    \label{fig:teaser}
\end{figure}

\section{Introduction}
\label{sec:introduction}

Multi-fingered dexterous hands offer rich physical interaction
capabilities beyond parallel grippers, but exploiting these capabilities
requires searching a substantially larger space of contact configurations,
force distributions, and coordinated finger motions. Visuomotor policies
address these demands through demonstrations and interaction
data~\citep{chi2023diffusionpolicy,kim2024openvla,black2025pi0}, yet they
often couple perception and control with specific hand kinematics,
requiring additional data or adaptation for new tasks and hand
morphologies. Agentic coding methods instead couple foundation models
with grasp synthesis, motion planning, and simulation
feedback~\citep{liang2023cap,fu2026capx,shen2026embodiedswe,ruan2026pyruadex}.
Running this exploration loop independently for every task incurs
prohibitive computational overhead, while recent code-caching agents tie
skill reuse to task-level program repairs~\citep{lu2026aspire,he2026skill2real}.
To amortize physical exploration across tasks and embodiments, we ask a
foundational question: \emph{What is the right physical unit of reuse for
dexterous manipulation, and how compact can a skill basis be while
spanning diverse tasks and hand morphologies?}

Semantically diverse tasks share recurring physical mechanisms. Closing a
cabinet door, folding a pair of glasses, and lowering a hinged lid differ
in geometry and approach direction, yet all three obey revolute joint
kinematics. Similarly, transporting a mug, relocating a tool, and placing
an item in a bin all require establishing stable contact, moving a rigid
body through free space, and releasing it safely. Complex tasks chain
these state changes with varying geometric parameters and bimanual roles.
We posit that recurring physical transitions form a \emph{physical narrow
waist} between open-ended semantic instructions and high-dimensional
dexterous control, as illustrated in Fig.~\ref{fig:teaser}. Identifying
this narrow waist requires the right granularity. An overly coarse skill
for \emph{closing} mixes incompatible prismatic and revolute mechanics
within a single program, whereas an overly fine taxonomy creates a
separate program for each object category and forfeits reuse. A reusable
basis must therefore group variations with compatible physical mechanics,
discover reliable contact strategies for each group, and preserve those
contact relations across object geometries and hand morphologies.

We introduce \textbf{DexRUA-Zero}, an agentic framework that autonomously
discovers, compiles, and composes a compact physical skill basis for
dexterous manipulation. Starting from an embodiment-agnostic corpus of
task descriptions, a hierarchical discovery procedure decomposes
instructions into object-centric state transitions and clusters them by
physical compatibility, parameterizability, and functional consistency.
By compiling recurring physical transitions into reusable programs,
DexRUA-Zero converts repeated task-specific exploration into cumulative
physical knowledge acquisition. The skill basis expands incrementally
as previously uncovered physical transitions arise.

For each selected specification, an offline coding agent synthesizes
randomized simulation scenes and explores executable programs using
physical feedback. Central to both compilation and deployment is the
\emph{functional contact skeleton}, which serves two complementary
purposes. During offline compilation, it structures physical search by
separating discrete contact strategies, such as pinching versus hooking,
from continuous pose and trajectory refinement. Once a program passes
validation on held-out scenes, it enters the frozen skill basis. At
runtime, a vision-language agent sequences validated skills using
preconditions, postconditions, and live scene geometry. The same contact
skeleton defines object-frame contact targets for a Contact Hardware
Abstraction Layer, denoted Contact HAL, which maps shared contact
commands into embodiment-specific joint configurations. This unified
contact abstraction preserves the compiled interaction strategy across
different hands and arms, enabling zero-shot composition and
cross-embodiment execution without modifying the underlying skill
programs.

We evaluate DexRUA-Zero across 10,224 task descriptions from
RoboUniverse-10K~\citep{liu2026robouniverse}, four simulation benchmarks,
and physical hardware. Our contributions are threefold.

\begin{itemize}
    \item \textbf{Physical skill basis discovery and scaling.}
    We formalize skill-basis compactness through structural coverage,
    discover 66 canonical physical specifications across 10,224 task
    instructions, and characterize the diminishing discovery rate as
    semantic task diversity grows.

    \item \textbf{Unified contact abstraction for compilation and transfer.}
    We introduce functional contact skeletons to structure offline
    physical exploration on independently synthesized simulation assets
    and preserve object-centric interaction strategies through Contact
    HAL. This unified abstraction enables 24 compiled core skills to
    execute across single-arm, bimanual, and cross-hand embodiments
    without skill modifications.

    \item \textbf{Amortized physical exploration and zero-shot generalization.}
    We quantify the benefits of shared and incremental skill compilation,
    demonstrate zero-shot composition across four simulation benchmarks
    using only four to eleven distinct skills per benchmark, and validate
    physical deployment on an xArm7 equipped with an XHand.
\end{itemize}

\section{Related Work}
\label{sec:related}

\subsection{Dexterous Manipulation and Reusable Skill Learning}
Generative grasp models provide strong geometric priors for static
contact initiation across diverse objects and hand
morphologies~\citep{wang2023dexgraspnet,zhang2024dexgraspnet2,wei2025dro,fei2026trograsp,yuan2026grasps2dexterity}.
Sequential manipulation demands more than initial grasp synthesis,
requiring the hand to sustain forces through articulated motion and leave
objects ready for subsequent steps. Visuomotor policies and
human-in-the-loop reinforcement learning address these long-horizon
demands through demonstrations and online
interaction~\citep{chi2023diffusionpolicy,kim2024openvla,black2025pi0,luo2025precise,chen2023sequential},
at the cost of extensive task-specific data collection.

Task and motion planning, neuro-symbolic planning, and skill discovery
pursue reuse through modular abstractions. Logic Geometric Programming
couples symbolic action skeletons with continuous geometric
optimization~\citep{toussaint2015lgp}, while neuro-symbolic and
bottom-up discovery methods extract reusable operators from
demonstrations~\citep{silver2023neurosymbolic,zhu2022buds,wan2024lotus}.
Those approaches depend on predefined symbolic domains or existing
action trajectories. DexRUA-Zero instead takes the object-centric
physical state transition as the unit of reuse, discovering candidate
specifications from task descriptions before running any physical
simulation.

\subsection{Agentic Programming and Physical Knowledge Accumulation}
Language-guided execution frameworks ground high-level plans in robot
affordances, tool-calling programs, or relational keypoint
constraints~\citep{ichter2022saycan,liang2023cap,huang2024rekep}.
Recent coding agents close the loop with simulation, diagnosing execution
failures and iteratively revising control
programs~\citep{fu2026capx,shen2026embodiedswe}. PyRUA-Dex extends this
paradigm to bimanual dexterous manipulation through exploration,
distillation, and refinement~\citep{ruan2026pyruadex}.

The broader literature on dynamic agent skills frames reusable skills
as evolving artifacts managed through proposal, verification, retrieval,
composition, and maintenance~\citep{li2026dynamic}. Because task-specific
synthesis repeats physical search on similar objects, newer robotic systems
accumulate reusable code over time. ASPIRE
distills verified program repairs into a growing skill
library~\citep{lu2026aspire}, and Skill2Real composes locally learned
skills through a shared sim-to-real robot interface~\citep{he2026skill2real}.
However, binding reuse to task-level code repairs leaves skill
granularity tied to the sequence of encountered tasks. DexRUA-Zero
decouples discovery from per-task repair by grouping task variations into
canonical physical transitions first, then compiling parameterized
programs per transition and evaluating structural coverage, runtime skill
usage, and amortized exploration cost.

\subsection{Functional Contacts and Cross-Embodiment Transfer}
Object-centric contact representations are widely used to anchor grasp
synthesis, affordance prediction, and contact-rich
planning~\citep{li2023contact2grasp,mo2021where2act,omar2026learning,cheng2024hidex}.
Expressing contacts in the object frame keeps interaction targets
invariant to object pose changes. To bridge kinematic differences across
hands, retargeting methods map demonstrations using geometric,
topological, or contact-anchored
constraints~\citep{handa2020dexpilot,wu2026toporetarget,dai2026card},
while GOTT reuses an object-centric primitive across
embodiments~\citep{liu2026gott}.

DexRUA-Zero unifies offline exploration and cross-embodiment execution
under a single functional contact skeleton. During compilation, the
skeleton constrains discrete contact search over functional hand regions.
During deployment, the same skeleton defines the object-frame contact
targets that Contact HAL realizes on compatible target hands, preserving
the compiled interaction strategy across kinematic variations.

\section{Problem Formulation}
\label{sec:problem}

We consider the space $\mathfrak{T}$ of tabletop manipulation tasks
involving rigid and articulated objects across single-arm and bimanual
settings. While our physical evaluation focuses on this domain, the
discovery corpus also spans broader interaction specifications beyond it.
Given a source embodiment $\mathcal{R}$ with joint configuration space
$\mathcal{A}_\mathcal{R}$, foundational grasping and planning tools
$\mathcal{U}$, a geometric perception module $\mathcal{N}$, and an
embodiment-agnostic corpus $\mathcal{D}_{\mathrm{corpus}}$ of task and
scene descriptions, DexRUA-Zero builds a compact physical skill basis for
zero-shot composition, incremental extension, and cross-embodiment
transfer.

\textbf{Compact physical skill basis.}
Offline discovery extracts a set of canonical physical specifications,
from which compilation produces a basis
$\mathcal{B}_K = \{S_1, \ldots, S_K\}$ of $K$ independently callable
skills. Each compiled skill is a five-tuple
\begin{equation}
    S_k = (P_k, Q_k, \Gamma_k, \pi_k, \mathcal{M}_k).
    \label{eq:skill_definition}
\end{equation}
Here $P_k$ and $Q_k$ denote preconditions and postconditions, $\Gamma_k$
is a validated functional contact skeleton, $\pi_k$ is an executable
control program, and $\mathcal{M}_k$ stores skill metadata. For any
subset $\mathcal{B} \subseteq \mathcal{B}_K$ and task $\mathcal{T}$
sampled from a distribution $\mathcal{P}_{\mathfrak{T}}$, structural task
coverage measures whether finite sequences in $\mathcal{B}^*$ cover all
required abstract physical transitions:
\begin{equation}
    C_{\mathrm{task}}(\mathcal{B}) =
    \Pr_{\mathcal{T} \sim \mathcal{P}_{\mathfrak{T}}}
    \bigl[\exists\,\sigma \in \mathcal{B}^* :
          \sigma \models_{\mathrm{abs}} \mathcal{T}\bigr].
    \label{eq:task_coverage}
\end{equation}
We formalize basis compactness as minimizing the number of skills needed
to cover at least a $1 - \epsilon$ fraction of tasks for
$\epsilon \in [0, 1)$,
\begin{equation}
    \min_{\mathcal{B} \subseteq \mathcal{B}_K} |\mathcal{B}|
    \quad \text{s.t.}\quad
    C_{\mathrm{task}}(\mathcal{B}) \ge 1 - \epsilon.
    \label{eq:compact_basis}
\end{equation}
Structural coverage isolates representational completeness from downstream
geometric grounding and execution reliability. In the corpus analysis, we
measure structural coverage over discovered canonical specifications
independently of physical execution outcomes, and we evaluate compiled
execution separately in Section~\ref{sec:experiments}.

\textbf{Amortized and incremental compilation.}
Compiling $M$ tasks independently incurs cumulative offline exploration
cost $\mathrm{Cost}_{\mathrm{task}}(M)$, whereas compiling a shared
$K$-skill basis incurs a one-time cost $\mathrm{Cost}_{\mathrm{basis}}(K)$.
For a fixed library, the average compilation cost amortizes as $1/M$
across covered tasks:
\begin{equation}
\begin{aligned}
    \mathrm{Cost}_{\mathrm{task}}(M)
    &= \sum_{m=1}^{M} \gamma_m^{\mathrm{task}}, \\
    \mathrm{Cost}_{\mathrm{basis}}(K)
    &= \sum_{k=1}^{K} \gamma_k^{\mathrm{skill}}
       + \gamma_{\mathrm{rej}}, \\
    \overline{\mathrm{Cost}}_{\mathrm{basis}}(M)
    &= \frac{\mathrm{Cost}_{\mathrm{basis}}(K)}{M}
    \propto M^{-1}.
\end{aligned}
\label{eq:compilation_cost}
\end{equation}
Both $\gamma_m^{\mathrm{task}}$ and $\gamma_k^{\mathrm{skill}}$ include
failed revision rounds during compilation, and $\gamma_{\mathrm{rej}}$
retains the full exploration cost of candidate specifications rejected
before validation.

When the task distribution or discovery corpus expands, newly required
transitions extend the compiled library without modifying existing
skills:
\begin{equation}
    \mathcal{B}_{K'}
    = \mathcal{B}_K \cup \Delta\mathcal{B},
    \qquad K' = K + |\Delta\mathcal{B}|,
    \label{eq:basis_extension}
\end{equation}
with $\Delta\mathcal{B} \cap \mathcal{B}_K = \emptyset$. The marginal
offline compilation cost is
\begin{equation}
    \Delta\mathrm{Cost}_{\mathrm{basis}}
    =
    \sum_{S_k \in \Delta\mathcal{B}}
    \gamma_k^{\mathrm{skill}}
    + \gamma_{\mathrm{rej}}^{\Delta},
    \label{eq:incremental_cost}
\end{equation}
where $\gamma_{\mathrm{rej}}^{\Delta}$ accounts for candidates rejected
during extension.

\textbf{Zero-shot composition and transfer.}
We define zero-shot execution at the level of physical skill acquisition.
Before evaluation, all available skill programs, their contact skeletons,
and the tool interfaces are fixed. For an unseen task, a runtime agent
may use a VLM for scene understanding, select and sequence skills, bind
objects and hand roles, call existing tools, solve geometric planning
problems, and replan from execution feedback. These operations require
no task-specific demonstrations, physical training, weight updates,
skill-code edits, or synthesis of new control programs. The agent does
not directly generate low-level robot actions. Instead, the frozen
programs and configured execution backend realize the selected skills,
with runtime parameter binding, trajectory optimization, and built-in
recovery handled during execution. On an evaluation benchmark
$\mathcal{D} \subseteq \mathfrak{T}$, the available library
$\mathcal{B}_{\mathrm{avail}} \subseteq \mathcal{B}_K$ remains unchanged,
and distinct skills executed across evaluation traces form
$\mathcal{B}_{\mathrm{used}} \subseteq \mathcal{B}_{\mathrm{avail}}$.
Transferring to a target embodiment $\mathcal{R}'$ keeps the skill
library fixed and replaces only the task-independent embodiment backend
$\Psi_{\mathcal{R}}$ with $\Psi_{\mathcal{R}'}$ mapping shared contact
commands into $\mathcal{A}_{\mathcal{R}'}$.

\begin{figure*}[!t]
    \centering
    \includegraphics[width=\textwidth]{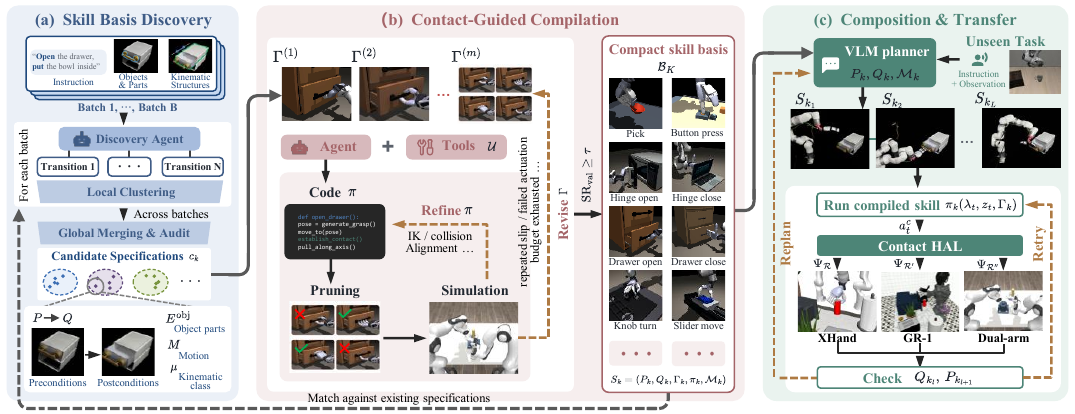}
    \caption{Overview of DexRUA-Zero. The framework discovers canonical
    physical specifications from task descriptions, compiles white-box
    programs via two-level contact search in simulation, and composes
    validated skills zero-shot across unseen tasks and robot hands.}
    \label{fig:pipeline}
\end{figure*}

\section{Method}
\label{sec:method}

Figure~\ref{fig:pipeline} outlines the three stages of DexRUA-Zero. A
discovery agent extracts canonical physical transitions from task text,
an offline coding agent compiles and validates contact-guided programs
in simulation, and a runtime vision-language agent composes those
programs across unseen scenes and embodiments.

\subsection{Physical Skill Basis Discovery}
\label{sec:basis_discovery}

Discovery operates purely over object-centric state changes in
$\mathcal{D}_{\mathrm{corpus}}$, requiring no demonstrations,
trajectories, or robot kinematics.

\textbf{Autonomous physical decomposition.}
The discovery agent parses each task instruction alongside its object
categories, functional parts, and kinematic structures into a sequence of
atomic physical transitions. Each transition records target parts and
supports $E^{\mathrm{obj}}$, required motion $M$, kinematic class $\mu$,
functional contact mechanism $\rho$, manipulator role $r$, and the state
predicates $P$ and $Q$ from Eq.~\eqref{eq:skill_definition}.
Predicates are canonicalized so physically identical state changes carry
the same representation regardless of object naming or scene context.

\textbf{Physics-guided clustering.}
The agent merges canonicalized transitions into reusable skill
specifications only when their structured physical fields satisfy three
explicit criteria.
\begin{itemize}
    \item \emph{Physical compatibility} enforces matching kinematic class
    $\mu$, keeping prismatic slides separate from revolute hinges.
    \item \emph{Parameterizability} merges geometric and target-state
    variations that admit shared control logic through runtime
    parameters.
    \item \emph{Functional consistency} requires the same canonical
    state-change predicates $(P, Q)$, contact mechanism $\rho$, and
    compatible manipulator role $r$.
\end{itemize}
Each cluster defines a specification
\begin{equation}
    c_k = (E_k^{\mathrm{obj}}, M_k, \mu_k, \rho_k, r_k, P_k, Q_k).
    \label{eq:skill_specification}
\end{equation}
Cabinet closing and glasses folding, for example, collapse into a single
revolute specification \texttt{Hinge Close} parameterized by joint axis,
contact surface, and target angle. Conversely, single-hand transport and
cooperative bimanual transport remain separate when their contact and
load-sharing requirements differ. This granularity preserves the physical
constraints needed for compilation while factoring out object identity,
pose, and other runtime parameters.

\textbf{Scalable hierarchical discovery.}
To process thousands of task descriptions within fixed context limits,
DexRUA-Zero partitions the corpus into batches, runs local decomposition
and clustering, and merges physically equivalent specifications across
batches. A global consistency pass audits the merged clusters against
the three physical criteria. Aggregation stops when no valid merges
remain. For corpus-scale measurement, we freeze the canonical taxonomy
obtained from the discovery stage and apply deterministic parsing rules
to count distinct matched specifications across three randomized
orderings. This protocol measures the growth of vocabulary occupancy
rather than rerunning open-ended discovery at each corpus size.
Appendix~\ref{app:discovery} details the measurement protocol.

\textbf{Candidate contact skeletons.}
For each specification $c_k$, the agent proposes candidate $H$-phase
functional contact skeletons
\begin{equation}
    \Gamma = \bigl[(E_h, \rho_h, M_h)\bigr]_{h=1}^{H},
    \label{eq:contact_skeleton}
\end{equation}
covering contact establishment, actuation, and release. At phase $h$,
$E_h$ binds functional hand regions to object parts, $\rho_h$ selects a
contact primitive such as opposing grasp, hook, push, slide, or release,
and $M_h$ defines the phase motion. In bimanual tasks, $E_h$ binds both
hands simultaneously and assigns complementary roles such as
stabilization and actuation.

\subsection{Contact-Guided Physical Compilation}
\label{sec:compilation}

\textbf{Skill-conditioned scene construction.}
For each specification $c_k$ selected for compilation, DexRUA-Zero
automatically synthesizes articulated and rigid simulation assets and
instantiates randomized training scenes $\mathcal{D}_k^{\mathrm{train}}$
and held-out validation scenes $\mathcal{D}_k^{\mathrm{val}}$. Scene
randomization varies object scale, initial joint states, and placement
poses independently of all downstream evaluation benchmarks.
Figure~\ref{fig:skill_wall} in Appendix~\ref{app:skills} shows
representative skills explored on these independently generated assets.

\textbf{Agentic program synthesis.}
On $\mathcal{D}_k^{\mathrm{train}}$, an offline coding agent writes and
refines an executable program $\pi$ for source embodiment $\mathcal{R}$.
The agent autonomously decides when to invoke foundational tools
$\mathcal{U}$ for grasp proposals and motion planning alongside geometric
perception $\mathcal{N}$, assembling contact generation, filtering,
closed-loop execution, verification, and local recovery inside $\pi$.

\textbf{Two-level contact search.}
Unconstrained code search frequently stalls when an agent tweaks low-level
gains on a physically unviable grasp strategy. Holding $c_k$ fixed,
contact skeletons split search into two explicit levels:
\begin{equation}
    (\Gamma, \pi)
    \longrightarrow
    \begin{cases}
        (\Gamma, \pi') & \text{realization search}, \\
        (\Gamma', \pi') & \text{contact structure search}.
    \end{cases}
    \label{eq:hierarchical_update}
\end{equation}
Inverse kinematics failures, collisions, or alignment errors trigger
realization refinement in $\pi'$ while holding $\Gamma$ fixed. Repeated
slip, stalled actuation, or an exhausted refinement budget triggers a
structural switch to a new skeleton $\Gamma'$, such as replacing a
two-finger handle pinch with a multi-finger hook.

\textbf{Physical pruning and consolidation.}
Before running expensive physics rollouts, fast geometric reachability,
collision, and normal-alignment checks discard invalid candidates,
reserving simulation for contact stability, friction, and state-change
verification. When a candidate pair $(\Gamma_k, \pi_k)$ reaches at least
success threshold $\tau$ on $\mathcal{D}_k^{\mathrm{val}}$, the agent
consolidates $S_k$ into $\mathcal{B}_K$. Candidates that fail within the
revision budget are discarded, while their simulation and token costs
remain counted in $\gamma_{\mathrm{rej}}$ under
Eq.~\eqref{eq:compilation_cost}.

\textbf{Incremental skill compilation.}
Because offline physical compilation is computationally intensive,
DexRUA-Zero prioritizes high-frequency core specifications first and
supports on-demand expansion. When new task descriptions enter the
corpus or previously uncompiled long-tail transitions are needed, the
discovery stage matches their decomposed transitions against existing
skills. Covered transitions reuse validated programs directly, while
unmatched transitions enter the same scene synthesis, two-level search,
and validation pipeline to produce $\Delta\mathcal{B}$ in
Eq.~\eqref{eq:basis_extension}, with all extension costs tracked by
Eq.~\eqref{eq:incremental_cost}.

\subsection{Compositional and Cross-Embodiment Execution}
\label{sec:execution}

\textbf{Condition-aware zero-shot composition.}
Given an unseen task $\mathcal{T}$, the runtime agent uses VLM-based
scene understanding and inspects skill preconditions $P_k$,
postconditions $Q_k$, and metadata $\mathcal{M}_k$ to plan a sequence of
existing skill calls
\begin{equation}
    \sigma(\mathcal{T}) = [S_{k_1}, \ldots, S_{k_L}].
    \label{eq:skill_composition}
\end{equation}
At step $l$, geometric perception supplies live parameters $\lambda_t$
including contact surfaces, surface normals, joint axes, and motion
targets. The agent binds these parameters and may invoke existing tools,
while $\pi_{k_l}$ and the execution backend realize the action using
state feedback $z_t$. Before advancing, the runtime checks $Q_{k_l}$ and
$P_{k_{l+1}}$. Violations trigger local retries, built-in recovery
branches, or high-level replanning over $\mathcal{B}_{\mathrm{avail}}$.
Bimanual skills use the exact same planning interface, with coordinated
manipulator roles encoded directly in $\Gamma_k$.

\textbf{Contact hardware abstraction layer.}
Compiled programs never output robot-specific joint angles. Both
tool-generated grasps and geometry-driven contacts inside $\pi_k$ emit an
embodiment-independent contact command
\begin{equation}
    \begin{aligned}
        a_t^{c} &= \pi_k(\lambda_t, z_t, \Gamma_k), \\
        q_t^{\mathcal{R}} &= \Psi_{\mathcal{R}}(a_t^{c}), \qquad
        q_t^{\mathcal{R}'} = \Psi_{\mathcal{R}'}(a_t^{c}),
    \end{aligned}
    \label{eq:hal_interface}
\end{equation}
where $q_t^{\mathcal{R}} \in \mathcal{A}_{\mathcal{R}}$ and
$q_t^{\mathcal{R}'} \in \mathcal{A}_{\mathcal{R}'}$ are target joint
configurations. Each command $a_t^{c}$ specifies manipulator roles,
bound hand regions, object-frame contact positions
$\{p_i^*\}_{i \in \mathcal{I}_c}$, outward unit surface normals
$\{n_i^*\}_{i \in \mathcal{I}_c}$, and motion targets over active
contacts $\mathcal{I}_c$.

For any target embodiment $\mathcal{R}'$, the backend $\Psi_{\mathcal{R}'}$
solves for feasible joint configurations via object-frame contact
retargeting:
\begin{equation}
\begin{aligned}
    \min_{q' \in \mathcal{A}_{\mathcal{R}'}} \quad &
      w_{\mathrm{pos}} \sum_{i \in \mathcal{I}_c}
      \left\| f_i^{\mathcal{R}'}(q') - p_i^* \right\|_2^2 \\
    & + w_{\mathrm{norm}} \sum_{i \in \mathcal{I}_c}
      \left(1 + n_i^{\mathcal{R}'}(q')^\top n_i^*\right) \\
    & + w_{\mathrm{reg}} \mathcal{R}_{\mathrm{feas}}(q'),
\end{aligned}
\label{eq:retargeting}
\end{equation}
where $f_i^{\mathcal{R}'}(q')$ and $n_i^{\mathcal{R}'}(q')$ are the
position and outward unit normal of the bound hand region in the object
frame. The regularization term $\mathcal{R}_{\mathrm{feas}}$ penalizes
joint-limit violations, self-collisions, and inter-arm collisions for
bimanual robots, weighted by $w_{\mathrm{pos}}$, $w_{\mathrm{norm}}$,
and $w_{\mathrm{reg}}$. Matching contact locations and opposing surface
normals preserves functional contact geometry across differences in
finger length, degrees of freedom, and thumb opposition, while
closed-loop feedback corrects residual realization errors during
execution.

\section{Experimental Setup}
\label{sec:setup}

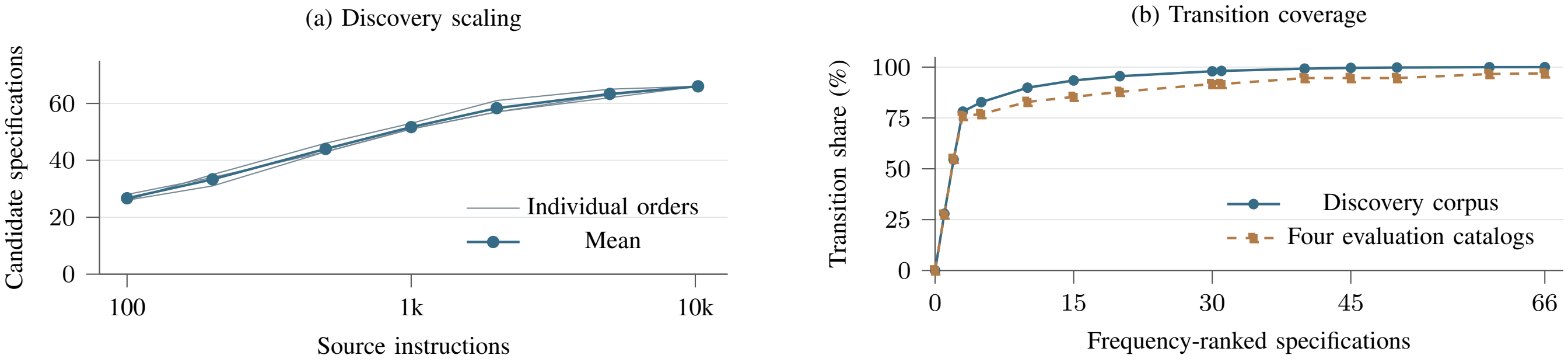
\begin{figure*}[!t]
    \centering
    \begin{minipage}[t]{0.48\textwidth}
    \centering
    \begin{tikzpicture}
    \begin{axis}[
        app plot,width=\linewidth,height=4.0cm,xmode=log,log basis x=10,
        xmin=80,xmax=13000,ymin=0,ymax=75,
        xtick={100,1000,10000},xticklabels={100,1k,10k},
        ytick={0,20,40,60},title={(a) Discovery scaling},
        xlabel={Source instructions},ylabel={Candidate specifications},
        ymajorgrids,
        legend style={font=\footnotesize,draw=none,at={(0.98,0.04)},anchor=south east}]
    \addplot[appGray,thin,mark=none] coordinates{(100,26)(200,35)(500,46)(1000,53)(2000,61)(5000,65)(10224,66)};
    \addlegendentry{Individual orders}
    \addplot[appGray,thin,mark=none,forget plot] coordinates{(100,28)(200,34)(500,43)(1000,51)(2000,57)(5000,63)(10224,66)};
    \addplot[appGray,thin,mark=none,forget plot] coordinates{(100,26)(200,31)(500,43)(1000,51)(2000,57)(5000,62)(10224,66)};
    \addplot[appBlue,thick,mark=*,mark size=1.6pt]
    coordinates{(100,26.67)(200,33.33)(500,44)(1000,51.67)(2000,58.33)(5000,63.33)(10224,66)};
    \addlegendentry{Mean}
    \end{axis}
    \end{tikzpicture}
    \end{minipage}\hfill
    \begin{minipage}[t]{0.48\textwidth}
    \centering
    \begin{tikzpicture}
    \begin{axis}[
        app plot,width=\linewidth,height=4.0cm,xmin=0,xmax=68,ymin=0,ymax=105,
        xtick={0,15,30,45,66},ytick={0,25,50,75,100},
        title={(b) Transition coverage},
        xlabel={Frequency-ranked specifications},ylabel={Transition share (\%)},
        ymajorgrids,
        legend style={font=\footnotesize,draw=none,at={(0.98,0.04)},anchor=south east}]
    \addplot[appBlue,thick,mark=*,mark size=1.3pt]
    coordinates{(0,0)(1,27.88)(2,54.54)(3,78.12)(5,82.78)(10,89.88)(15,93.44)(20,95.54)(30,97.96)(31,98.13)(40,99.26)(45,99.62)(50,99.81)(60,99.98)(66,100)};
    \addlegendentry{Discovery corpus}
    \addplot[appGold,thick,dashed,mark=square*,mark size=1.3pt]
    coordinates{(0,0)(1,27.43)(2,54.85)(3,75.96)(5,76.89)(10,82.90)(15,85.36)(20,87.83)(30,91.68)(31,91.68)(40,94.61)(45,94.61)(50,94.61)(60,96.61)(66,96.92)};
    \addlegendentry{Four evaluation catalogs}
    \end{axis}
    \end{tikzpicture}
    \end{minipage}
    \caption{Empirical scaling of physical skill discovery under a fixed
    canonical taxonomy. Panel a tracks inventory growth across three
    randomized corpus orderings. Panel b compares cumulative source
    frequency and identified-transition coverage on the four evaluation
    catalogs as specifications are added in source-frequency order.}
    \label{fig:compactness}
\end{figure*}

\textbf{Discovery corpus.}
We extract physical skill specifications from 10,224 filtered
RoboUniverse-10K instructions~\citep{liu2026robouniverse} after reserving
a held-out split and removing potentially overlapping or duplicate
records. The fixed-taxonomy scaling analysis uses seven cumulative
checkpoints across three randomized orderings. Skill programs are
compiled on independently synthesized assets, separate from downstream
benchmark training scenes. Appendix~\ref{app:discovery} details the
corpus accounting and matching protocol.

\textbf{Evaluation suite.}
We evaluate one shared frozen library of 24 compiled core skills on four
simulation benchmarks: Dex-LIBERO-90~\citep{liu2023libero}, RoboCasa
GR-1~\citep{robocasa,groot_n1}, DexJoCo-XHand~\citep{wang2026dexjoco}, and
Dex-RoboDojo~\citep{robodojo2026}. The Dex- prefix identifies adaptations
of originally gripper-equipped benchmarks to XHand. RoboCasa GR-1 retains
its native Fourier dexterous hands. DexJoCo-XHand denotes our XHand-equipped
configuration of DexJoCo, evaluated on single-hand and bimanual tasks. Evaluation permits VLM perception,
agentic planning, existing tool calls, and frozen skill execution under
the protocol in Section~\ref{sec:problem}, with only task-independent
embodiment backend configuration allowed beforehand. We additionally
evaluate physical execution on an xArm7 equipped with an XHand.

\textbf{Implementation.}
Offline compilation uses language-model coding agents coupled with
T(R,O) Grasp++~\citep{fei2026trograsp}, PyRoki, and OMPL inside Isaac Sim
and MuJoCo. Single-arm skills compile on a Franka Panda with an XHand,
while bimanual skills compile on a dual-arm dexterous source robot. Each
skill specification is compiled on 30 to 100 independently synthesized
scenes, with 20 held-out validation scenes and at most 40 revision rounds
per compilation attempt under an acceptance threshold of $\tau = 0.9$.
Perception combines RGB-D inputs, Grounding
DINO~\citep{liu2024groundingdino}, SAM2~\citep{ravi2025sam2}, and
FoundationPose~\citep{wen2024foundationpose} with known object geometry
and kinematics. Controlled comparisons match initial states, random
seeds, observations, tools, and budgets across all methods. Remaining
hyperparameters appear in Appendix~\ref{app:implementation}.

\textbf{Baselines and metrics.}
We compare shared skill compilation against one-shot code generation and
task-specific physical compilation, evaluate incremental extension
against independent full-basis compilation, and ablate contact guidance
and Contact HAL against unconstrained compilation and direct URDF
mapping. Published results from PyRUA-Dex~\citep{ruan2026pyruadex} and
policy baselines serve as contextual references under their native
protocols. We report discovered specification and compiled skill counts,
distinct skills invoked per benchmark, structural task and transition
coverage, task success rate (SR), and cumulative compilation cost
measured in revision rounds, simulation rollouts, tokens, and wall-clock
time.

\section{Experimental Results}
\label{sec:experiments}

\begin{table*}[!t]
    \centering
    \caption{Zero-shot compositional generalization with compact subsets of
    one frozen 24-skill library. The skill count denotes distinct compiled programs
    invoked across a benchmark. The eight DexJoCo-XHand skills ($^{*}$) are
    counted jointly across its single-hand and bimanual evaluation.}
    \label{tab:benchmarks_transfer}
    \footnotesize
    \setlength{\tabcolsep}{5pt}
    \begin{tabular*}{\textwidth}{@{\extracolsep{\fill}}llrrrr@{}}
    \toprule
    Benchmark & Embodiment & Tasks & Skills & Successes / Trials & SR (\%) \\
    \midrule
    Dex-LIBERO-90 & Panda + XHand & 90 & 7 & 315 / 450 & 70.0 \\
    RoboCasa GR-1 & GR-1 + Fourier hands & 24 & 4 & 345 / 480 & 71.9 \\
    DexJoCo-XHand, single-hand & Single-arm + XHand & 6 & 8$^{*}$ & 37 / 60 & 61.7 \\
    DexJoCo-XHand, bimanual & Dual-arm + XHand & 5 & 8$^{*}$ & 31 / 50 & 62.0 \\
    Dex-RoboDojo & Dual-arm + XHand & 42 & 11 & 176 / 420 & 41.9 \\
    \bottomrule
    \end{tabular*}
\end{table*}

\subsection{Emergence of a Compact Physical Skill Basis}
\label{sec:exp_compactness}

\textbf{Discovery scaling.}
Figure~\ref{fig:compactness}a reveals a rapidly diminishing discovery
rate under the fixed canonical taxonomy. The inventory reaches 66
specifications across 10,224 instructions, with the final 5,224
instructions adding only 2.67 specifications on average. The marginal
rate falls to 0.51 new specifications per thousand instructions,
indicating extensive reuse of physical transitions as semantic diversity
grows. We compile 24 high-frequency core specifications into executable
skills and leave long-tail specifications for incremental extension.
Appendices~\ref{app:skills} and~\ref{app:discovery} report the full
inventory and checkpoint data.

\textbf{Structural coverage and transition concentration.}
The three most frequent specifications account for over three-quarters
of source transitions, as shown in Fig.~\ref{fig:compactness}b. Across
four evaluation catalogs, the discovered vocabulary structurally covers
92.2\% of tasks and 96.9\% of identified transitions. The 35 specifications
matched in the union of the catalogs capture diverse manipulation
mechanisms, with residual coverage gaps concentrated in DexJoCo-XHand and
Dex-RoboDojo. Appendix~\ref{app:coverage} reports the full breakdown.
These offline counts characterize structural compatibility independently
of runtime skill selection and physical execution.

\subsection{Zero-Shot Compositional Generalization}
\label{sec:exp_generalization}

A single frozen library of 24 compiled skills transfers zero-shot across
all four simulation benchmarks without benchmark-specific training or
code edits. Table~\ref{tab:benchmarks_transfer} reports success rates of
41.9\% to 71.9\% using only four to eleven distinct skills per benchmark.
On Dex-LIBERO-90, shared skill compilation achieves 70.0\% success
compared with 6.7\% for one-shot code generation under matched
evaluation conditions. The shared library amortizes physical exploration
before deployment and supports repeated composition without synthesizing
new control programs for each task. Appendix~\ref{app:benchmarks} provides
additional published reference results under their native protocols,
including policy baselines and task-specific PyRUA-Dex synthesis.

\begin{figure}[!t]
    \centering
    \includegraphics[width=\columnwidth]{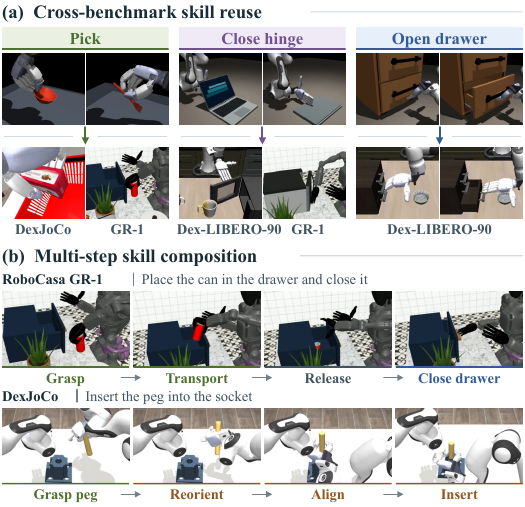}
    \caption{Qualitative skill reuse and zero-shot composition.
    Compiled skills generalize across object geometries,
    articulated mechanisms, and bimanual tasks.}
    \label{fig:skill_atlas}
\end{figure}

\textbf{Compactness of executable skill usage.}
Each benchmark invokes fewer than half of the compiled programs.
Parameter binding, skill composition, and runtime planning absorb much
of the semantic diversity while preserving a shared physical library.
These counts measure observed invocations. For instance, RoboCasa GR-1
uses four distinct skills across 24 tasks, while Dex-RoboDojo invokes
eleven across 42 tasks. The same compiled library serves both single-hand
and bimanual execution. Figure~\ref{fig:skill_atlas}
illustrates cross-task reuse and multi-step composition, and
Appendix~\ref{app:benchmarks} details the evaluation protocols.

\subsection{Physical Knowledge Accumulation and Reuse}
\label{sec:exp_accumulation}

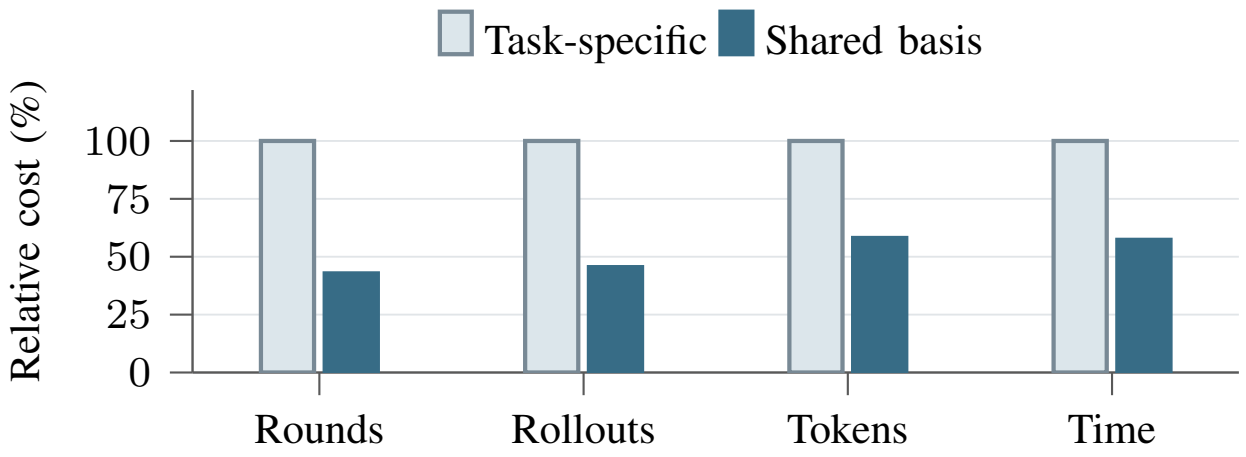
\begin{figure}[!t]
    \centering
    \begin{tikzpicture}
    \begin{axis}[
        app plot,width=0.96\columnwidth,height=3.45cm,
        ybar, single ybar legend, bar width=10pt,ymin=0,ymax=122,
        symbolic x coords={Rounds,Rollouts,Tokens,Time},
        xtick=data,ytick={0,25,50,75,100},
        ylabel={Relative cost (\%)},
        enlarge x limits=0.16,ymajorgrids,
        legend style={font=\footnotesize,draw=none,at={(0.5,1.02)},anchor=south,
        legend columns=2},legend cell align=left]
    \addplot[fill=appLight,draw=appGray] coordinates{
        (Rounds,100)(Rollouts,100)(Tokens,100)(Time,100)};
    \addlegendentry{Task-specific}
    \addplot[fill=appBlue,draw=appBlue] coordinates{
        (Rounds,42.8)(Rollouts,45.5)(Tokens,58.1)(Time,57.3)};
    \addlegendentry{Shared basis}
    \end{axis}
    \end{tikzpicture}
    \caption{Measured physical compilation cost across 40 unseen
    Dex-LIBERO-90 tasks, normalized to independent task-specific
    compilation and inclusive of all failed revision attempts.}
    \label{fig:amortization}
\end{figure}

Sharing compiled physical skills reduces repeated offline exploration
while maintaining comparable execution success. Across 40 unseen
Dex-LIBERO-90 tasks, the shared basis reduces revision rounds by 57.2\%
and simulation rollouts by 54.5\% relative to task-specific compilation,
as shown in Fig.~\ref{fig:amortization}. The shared basis achieves
63.0\% success compared with 65.0\% for task-specific compilation.
All costs include failed revision attempts.

Incremental extension further reduces fresh compilation rounds by
50.5\% relative to rebuilding the full basis on a separate multi-domain
40-task panel, while retaining existing validated programs and comparable
execution success. Appendix~\ref{app:accumulation} reports the full cost
accounting and retention results.

\subsection{Contact-Guided Compilation and Transfer}
\label{sec:exp_compilation}

\begin{table}[!t]
    \centering
    \caption{Mechanism ablations for contact-guided compilation and
    cross-embodiment transfer under matched protocols.}
    \label{tab:compilation_efficiency}
    \footnotesize
    \setlength{\tabcolsep}{3pt}
    \begin{tabular*}{\columnwidth}{@{\extracolsep{\fill}}lrr@{}}
    \toprule
    Compilation ablation, 12 runs per method & Unconstrained & Guided \\
    \midrule
    Successful compilations & 9/12 & 11/12 \\
    Mean revision rounds & 30 & 18 \\
    Mean simulation rollouts & 120 & 70 \\
    Held-out SR (\%) & 65.0 & 85.0 \\
    \midrule
    GR-1 transfer SR, 480 trials & Direct URDF & Contact HAL \\
    \midrule
    Overall (\%) & 39.8 & 71.9 \\
    \bottomrule
    \end{tabular*}
\end{table}

\begin{figure}[!t]
    \centering
    \includegraphics[width=\columnwidth]{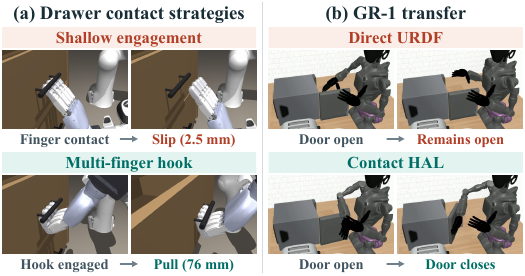}
    \caption{Mechanistic ablation visuals. Functional contact skeletons
    enable discrete strategy switching during compilation, and Contact
    HAL preserves opposing surface normals across hand kinematics.}
    \label{fig:contact_hal_qualitative}
\end{figure}

\begin{figure*}[!t]
    \centering
    \includegraphics[width=\textwidth]{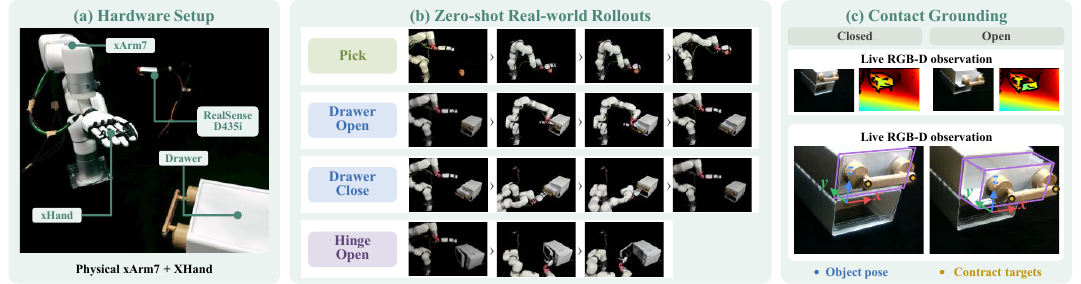}
    \caption{Zero-shot real-world deployment on an xArm7 equipped with an
    XHand. Five simulation-compiled skills achieve 43/50 successful
    trials across rigid and articulated objects without hardware
    retraining or skill edits. Panel b presents rollouts of four
    representative skills.}
    \label{fig:transfer_hardware}
\end{figure*}

Functional contact skeletons and Contact HAL improve compilation and
cross-embodiment execution under matched budgets, as detailed in
Table~\ref{tab:compilation_efficiency}. Two-level contact search reduces
revision rounds by 40.0\% and simulation rollouts by 41.7\%,
while raising held-out success from 65.0\% to 85.0\%. Separating contact strategy
switches from continuous pose refinement helps the agent abandon
infeasible strategies early.

Across 480 matched GR-1 trials, Contact HAL raises success from
39.8\% under direct URDF mapping to 71.9\%, an improvement of
32.1 percentage points. Direct joint mapping can
lose surface contact along articulated trajectories. Object-frame
optimization in Eq.~\eqref{eq:retargeting} preserves contact positions
and opposing normals. Figure~\ref{fig:contact_hal_qualitative}
illustrates these mechanisms, and Appendix~\ref{app:ablation} reports
additional ablations.

\subsection{Real-World Deployment}
\label{sec:exp_hardware}

Five simulation-compiled skills transfer directly to a physical xArm7
with XHand without hardware demonstrations, teleoperation, or code edits.
The system achieves 86.0\% success across 50 randomized rigid and
articulated manipulation trials. The five skills cover rigid-object
pickup and opening and closing of prismatic and revolute mechanisms.
Each skill is evaluated over ten randomized trials. The physical
experiments test whether the simulation-compiled interaction strategies
remain executable with live RGB-D grounding and a different arm.
Figure~\ref{fig:transfer_hardware} presents representative rollouts,
and Appendix~\ref{app:implementation}
details the hardware and randomization protocol.

\section{Discussion and Conclusion}
\label{sec:discussion_conclusion}

\textbf{Frequency versus necessity at the physical narrow waist.}
The discovery scaling and frequency concentration reveal a compact core
of recurring physical transitions. Compiling the high-frequency core
already supports zero-shot execution across four benchmarks. Rare
specifications nevertheless capture specialized contact mechanisms that
can determine whether long-tail multi-step tasks are feasible.
Incremental compilation balances the cost of acquiring these capabilities
with the breadth of task coverage.

\textbf{From skill discovery to execution refinement.}
Structural matching measures the physical vocabulary, while end-to-end
success depends on planning, geometric grounding, contact realization,
and inter-skill transitions. The cumulative oracle replay in
Appendix~\ref{app:ablation} recovers 25 of 40 failed episodes by
supplying the correct skill sequence, scene geometry, and contact
targets. Fifteen episodes remain unresolved after all three interventions.
These results motivate improving the execution stack alongside continued
expansion of the physical skill basis.
Contact HAL separates interaction strategy from hardware kinematics,
allowing backend improvements to benefit skills sharing the interface.
Together, the two analyses distinguish missing physical capabilities
from planning and execution errors.

\textbf{Limitations and future directions.}
Our compiled library currently focuses on 24 high-frequency rigid and
articulated manipulation skills. The remaining 42 specifications in the
66-specification inventory define a roadmap for ongoing incremental
compilation. Future expansion will prioritize skills according to their
marginal contribution to task coverage while preserving the validated
core library. Extending the executable basis to deformable objects,
granular media, liquids, tool-mediated interactions, and dynamic in-hand
manipulation will require richer simulation and contact models. Extending
Contact HAL and functional contact skeletons beyond rigid kinematics
will also require encoding time-varying contact forces and torques,
compliance, and deformable contact geometry. In addition, our current perception pipeline
relies on known object geometry and kinematics for articulated grounding,
and relaxing this assumption toward open-world geometric estimation is an
important next step. Finally, our real-world experiments evaluate
individual skills rather than extended multi-skill chains, where small
placement errors at the end of one skill can shift the contact geometry
required by the next and demand closed-loop cross-skill recovery.

\textbf{Conclusion.}
We presented DexRUA-Zero, an agentic framework that discovers recurring
physical transitions from task descriptions, compiles core transitions
into contact-guided white-box skills, and composes them zero-shot
across unseen tasks and robot embodiments. Across 10,224 task
descriptions, discovery identifies 66 canonical specifications, from
which a frozen library of 24 compiled skills spans four simulation
benchmarks using only four to eleven skills per benchmark and achieves
86.0\% zero-shot success on physical hardware. Structuring agentic
exploration around a compact physical skill basis substantially lowers
exploration cost while supporting incremental knowledge accumulation and
cross-hand transfer.

\raggedbottom
\FloatBarrier
\begingroup
\renewcommand{\bibfont}{\normalsize\raggedright}
\setlength{\bibsep}{0pt plus 0.5pt}
\bibliographystyle{plainnat}
\bibliography{references}
\endgroup

\clearpage
\appendices

\raggedbottom
\makeatletter
\setlength{\@fptop}{0pt}
\setlength{\@fpsep}{8pt}
\setlength{\@dblfptop}{0pt}
\setlength{\@dblfpsep}{8pt}
\makeatother

\twocolumn[{
\section{Physical Skill Library}
\label{app:skills}
\vspace{2pt}
\begin{minipage}{\textwidth}
\centering
\captionof{table}{Discovered physical skill specification inventory and structural
matching frequencies. S: single-hand, B: cooperative bimanual, H:
handover, A: stabilizer-actuator. L: Dex-LIBERO-90, G: RoboCasa GR-1,
J: DexJoCo-XHand, D: Dex-RoboDojo.}
\label{tab:skill_inventory}
\scriptsize
\setlength{\tabcolsep}{1.8pt}
\begin{minipage}[t]{0.48\textwidth}
\centering
\begin{tabular*}{\linewidth}{@{\extracolsep{\fill}}rlcrrrrr@{}}
\toprule
ID & Specification & Role & Source & L & G & J & D \\
\midrule
01 & Object transport & S & 7{,}395 & 80 & 24 & 2 & 72 \\
02 & Object pickup & S & 7{,}074 & 80 & 24 & 4 & 70 \\
03 & Stable placement and release & S & 6{,}255 & 76 & 24 & 2 & 35 \\
04 & Thin-handle grasp & S & 624 & -- & -- & 2 & 4 \\
05 & Surface wiping & S & 611 & -- & -- & -- & -- \\
06 & Hinge closing & S & 551 & 1 & 4 & 3 & 2 \\
07 & Stable stacking & S & 445 & -- & -- & -- & 12 \\
08 & Hinge opening & S & 350 & 1 & -- & 1 & -- \\
09 & Lid removal & S & 276 & -- & -- & -- & 1 \\
10 & Press activation & S & 263 & -- & -- & 6 & 8 \\
11 & Toppling & S & 262 & -- & -- & -- & -- \\
12 & Lid closure & S & 206 & -- & -- & -- & 1 \\
13 & Planar pushing & S & 168 & -- & -- & 1 & 2 \\
14 & Drawer closing & S & 167 & 8 & 2 & -- & -- \\
15 & Mid-air handover & H & 141 & -- & -- & -- & 2 \\
16 & Material pouring & S & 138 & -- & -- & -- & 3 \\
17 & Drawer opening & S & 130 & 5 & -- & -- & -- \\
18 & Granular pouring & S & 107 & -- & -- & -- & 1 \\
19 & Sweeping loose objects & S & 94 & -- & -- & -- & 1 \\
20 & Rotary adjustment & S & 87 & 5 & -- & -- & 1 \\
21 & Nested placement & S & 83 & 4 & -- & -- & 2 \\
22 & Edge pinch & S & 76 & -- & -- & -- & -- \\
23 & Hanging & S & 76 & -- & -- & -- & 2 \\
24 & Cooperative transport & B & 69 & -- & -- & 3 & -- \\
25 & Liquid pouring & S & 68 & -- & -- & -- & 1 \\
26 & Cooperative placement & B & 60 & -- & -- & 1 & -- \\
27 & Cooperative lifting & B & 58 & -- & -- & 7 & -- \\
28 & Cable routing & S & 55 & -- & -- & -- & -- \\
29 & Zipper pulling & S & 51 & -- & -- & -- & -- \\
30 & Stabilize and manipulate & A & 46 & -- & -- & 2 & 3 \\
31 & Thread loosening & S & 46 & -- & -- & -- & -- \\
32 & Material stirring & S & 46 & -- & -- & -- & -- \\
33 & Press shaping & S & 42 & -- & -- & -- & -- \\
\bottomrule
\end{tabular*}
\end{minipage}\hfill
\begin{minipage}[t]{0.48\textwidth}
\centering
\begin{tabular*}{\linewidth}{@{\extracolsep{\fill}}rlcrrrrr@{}}
\toprule
ID & Specification & Role & Source & L & G & J & D \\
\midrule
34 & Line folding & S & 40 & -- & -- & -- & -- \\
35 & Material cutting & S & 34 & -- & -- & -- & -- \\
36 & Tool-mediated pushing & S & 32 & -- & -- & -- & 1 \\
37 & Liquid stirring & S & 31 & -- & -- & -- & -- \\
38 & Axial insertion & S & 29 & -- & -- & 3 & 14 \\
39 & Pivot-assisted flipping & S & 24 & -- & -- & -- & 1 \\
40 & Granular scooping & S & 23 & -- & -- & -- & -- \\
41 & Cooperative handle grasp & B & 23 & -- & -- & -- & -- \\
42 & Path drawing & S & 21 & -- & -- & -- & -- \\
43 & Cloth-edge lifting & S & 21 & -- & -- & -- & -- \\
44 & Unfolding and flattening & S & 15 & -- & -- & -- & -- \\
45 & Cable coiling & S & 14 & -- & -- & -- & -- \\
46 & Granular sieving & S & 13 & -- & -- & -- & -- \\
47 & Granular stirring & S & 10 & -- & -- & -- & -- \\
48 & Material scooping & S & 10 & -- & -- & -- & -- \\
49 & Object rolling & S & 9 & -- & -- & -- & -- \\
50 & Direct striking & S & 9 & -- & -- & -- & -- \\
51 & Planar alignment & S & 7 & -- & -- & -- & 1 \\
52 & Tool-mediated pressing & S & 7 & -- & -- & -- & -- \\
53 & Toss placement & S & 6 & -- & -- & -- & 4 \\
54 & Fixture manipulation & S & 5 & -- & -- & 4 & -- \\
55 & Load-preserving transport & S & 5 & -- & -- & 1 & -- \\
56 & Moving-object interception & S & 4 & -- & -- & -- & 2 \\
57 & Cable weaving & S & 4 & -- & -- & -- & -- \\
58 & Cooperative folding & B & 3 & -- & -- & -- & 1 \\
59 & Cooperative stacking & B & 2 & -- & -- & -- & -- \\
60 & Cooperative nesting & B & 1 & -- & -- & -- & -- \\
61 & Cooperative unfolding & B & 1 & -- & -- & -- & -- \\
62 & Cooperative edge grasp & B & 1 & -- & -- & -- & -- \\
63 & Cooperative load-preserving transport & B & 1 & -- & -- & -- & -- \\
64 & Axial extraction & S & 1 & -- & -- & -- & -- \\
65 & Cooperative alignment & B & 1 & -- & -- & -- & -- \\
66 & Tool-mediated striking & S & 1 & -- & -- & 1 & 1 \\
\bottomrule
\end{tabular*}
\end{minipage}
\end{minipage}
\par\medskip
\begin{minipage}{\textwidth}
    \centering
    \begin{minipage}[t]{0.325\linewidth}
    \centering\footnotesize
    \begin{tikzpicture}
    \begin{semilogyaxis}[app plot,width=0.94\linewidth,height=3.35cm,
      xmin=0,xmax=67,ymin=0.8,ymax=12000,xtick={1,20,40,66},xticklabels={1,20,40,66},
      ytick={1,10,100,1000,10000},yticklabels={1,10,100,1k,10k},minor tick num=0,
      xlabel={Specification rank},ylabel={Occurrences},ymajorgrids,
      title={(a) Rank--frequency}]
    \addplot[appBlue,mark=none] coordinates {(1,7395) (2,7074) (3,6255) (4,624) (5,611) (6,551) (7,445) (8,350) (9,276) (10,263) (11,262) (12,206) (13,168) (14,167) (15,141) (16,138) (17,130) (18,107) (19,94) (20,87) (21,83) (22,76) (23,76) (24,69) (25,68) (26,60) (27,58) (28,55) (29,51) (30,46) (31,46) (32,46) (33,42) (34,40) (35,34) (36,32) (37,31) (38,29) (39,24) (40,23) (41,23) (42,21) (43,21) (44,15) (45,14) (46,13) (47,10) (48,10) (49,9) (50,9) (51,7) (52,7) (53,6) (54,5) (55,5) (56,4) (57,4) (58,3) (59,2) (60,1) (61,1) (62,1) (63,1) (64,1) (65,1) (66,1)};
    \end{semilogyaxis}
    \end{tikzpicture}
    \end{minipage}\hfill
    \begin{minipage}[t]{0.325\linewidth}
    \centering\footnotesize
    \begin{tikzpicture}
    \begin{axis}[app plot,width=0.94\linewidth,height=3.35cm,
      xmin=0,xmax=66,ymin=0,ymax=105,xtick={0,15,30,45,66},xticklabels={0,15,30,45,66},
      ytick={0,25,50,75,100},yticklabels={0,25,50,75,100},xlabel={Top-$K$ specifications},
      ylabel={Source share (\%)},ymajorgrids,title={(b) Cumulative share}]
    \addplot[appBlue,mark=none] coordinates {(0,0) (1,27.876) (2,54.542) (3,78.121) (4,80.473) (5,82.777) (6,84.854) (7,86.531) (8,87.851) (9,88.891) (10,89.882) (11,90.87) (12,91.647) (13,92.28) (14,92.909) (15,93.441) (16,93.961) (17,94.451) (18,94.854) (19,95.209) (20,95.537) (21,95.85) (22,96.136) (23,96.423) (24,96.683) (25,96.939) (26,97.165) (27,97.384) (28,97.591) (29,97.783) (30,97.957) (31,98.13) (32,98.304) (33,98.462) (34,98.613) (35,98.741) (36,98.862) (37,98.978) (38,99.088) (39,99.178) (40,99.265) (41,99.352) (42,99.431) (43,99.51) (44,99.566) (45,99.619) (46,99.668) (47,99.706) (48,99.744) (49,99.778) (50,99.812) (51,99.838) (52,99.864) (53,99.887) (54,99.906) (55,99.925) (56,99.94) (57,99.955) (58,99.966) (59,99.974) (60,99.977) (61,99.981) (62,99.985) (63,99.989) (64,99.992) (65,99.996) (66,100)};
    \addplot[appGold,only marks,mark=*,mark size=1.5pt] coordinates {(3,78.12)(15,93.44)};
    \node[font=\scriptsize,anchor=north west,text=appInk] at (axis cs:4,76) {78.1\%};
    \node[font=\scriptsize,anchor=north west,text=appInk] at (axis cs:15,92) {93.4\%};
    \end{axis}
    \end{tikzpicture}
    \end{minipage}\hfill
    \begin{minipage}[t]{0.325\linewidth}
    \centering\footnotesize
    \begin{tikzpicture}
    \begin{axis}[app plot,width=0.79\linewidth,height=3.35cm,xbar,
      bar width=5pt,xmin=0,xmax=60,xtick={0,20,40,60},xticklabels={0,20,40,60},
      ytick={0,1,2,3},yticklabels={Single-hand,Cooperative,Handover,Stabilize/act.},
      y dir=reverse,ymin=-0.5,ymax=3.5, xlabel={Specifications},xmajorgrids,
      title={(c) Manipulator roles},nodes near coords,
      every node near coord/.append style={font=\scriptsize,text=appInk}]
    \addplot[fill=appBlue,draw=none] coordinates {(53,0)(11,1)(1,2)(1,3)};
    \end{axis}
    \end{tikzpicture}
    \end{minipage}
    
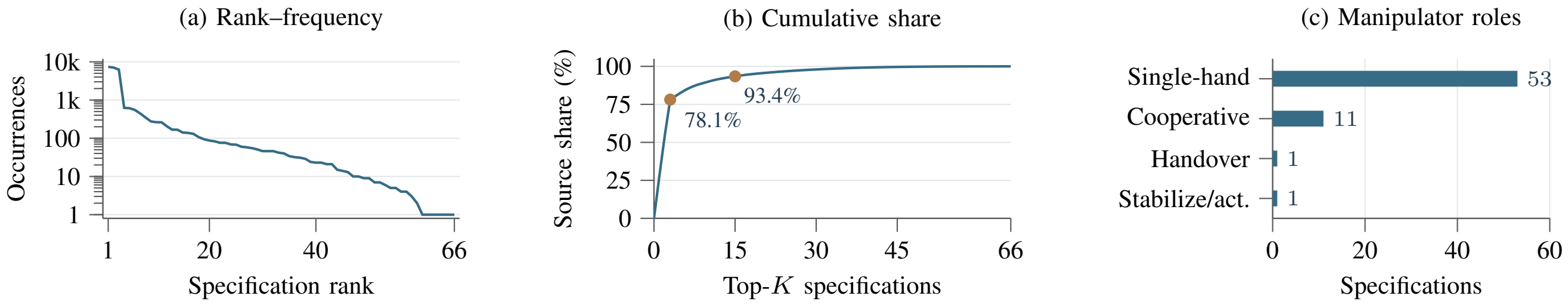
\captionof{figure}{Long-tailed distribution of physical specifications. Panels a and b
    show rank-frequency and cumulative source occurrence share, respectively.
    Panel c reports manipulator-role counts across all 66 specifications.}
    \label{fig:app_skill_longtail}
\end{minipage}
\par\medskip
}]

Corpus-level discovery over 10,224 task descriptions from
RoboUniverse-10K~\citep{liu2026robouniverse} identifies 66
canonical physical specifications covering single-arm rigid transport,
articulated mechanism actuation, bimanual coordination, and specialized
long-tail interactions. Each compiled skill augments its specification
with the preconditions, postconditions, functional contact skeleton,
executable program, and metadata defined in Eq.~\eqref{eq:skill_definition}.
Validation records associate each accepted skill with its verified
contact realizations, operational parameter ranges, and failure
boundaries. Because offline physical compilation in simulation is
computationally demanding, we currently compile 24 high-frequency core
specifications into the frozen executable library evaluated in
Section~\ref{sec:experiments}. The remaining long-tail and non-rigid
specifications are left unfrozen for ongoing incremental compilation as
new tasks require them.

\textbf{Discovered skill specification inventory.}
Table~\ref{tab:skill_inventory} lists all 66 discovered physical
specifications in frequency order. The source column counts occurrences
in the discovery corpus, whereas benchmark columns count matched
structural steps rather than successful runtime invocations. The role
distribution comprises 53 single-hand, 11 cooperative bimanual, one
handover, and one stabilizer-actuator specification. The inventory
defines the reusable physical transitions discovered across the corpus,
and the compilation registry stores the executable programs and
validation records for the 24 currently compiled core skills.
Figure~\ref{fig:app_skill_longtail} visualizes the frequency and role
distributions of the complete 66-specification inventory.

\begin{figure*}[!tp]
    \centering
    \includegraphics[width=\textwidth,height=0.72\textheight,keepaspectratio]{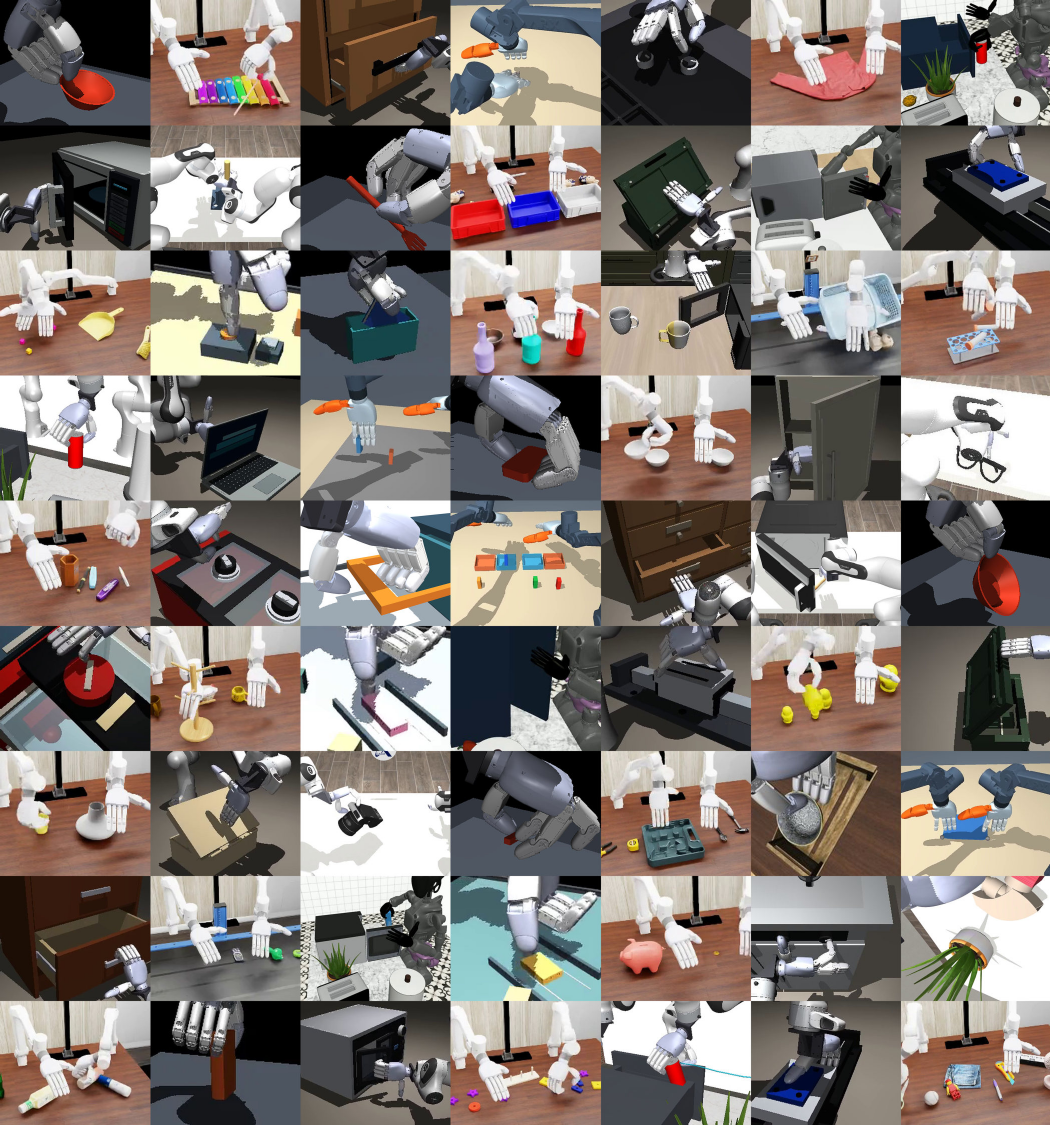}
    \caption{Autonomous physical skill compilation on agent-synthesized
    simulation assets. The coding agent explores and validates reusable
    manipulation programs across diverse object geometries and physical
    interactions independently of downstream benchmark scenes.}
    \label{fig:skill_wall}
\end{figure*}

\section{Discovery Corpus and Scaling}
\label{app:discovery}

\textbf{Corpus accounting.}
Table~\ref{tab:corpus_accounting} reports filtering and transition
parsing counts. Potentially overlapping records and duplicates are
removed, and 500 reserved records are excluded from evaluation.
After specification formation, deterministic parsing rules associated
with the frozen canonical taxonomy are applied uniformly for corpus-scale
measurement. Ambiguous or unmatched entries are retained in the audit
as unresolved texts.

\begin{table}[!ht]
\centering
\caption{Discovery corpus audit counts.}
\label{tab:corpus_accounting}
\footnotesize
\begin{tabular*}{\columnwidth}{@{\extracolsep{\fill}}lr@{}}
\toprule
Quantity & Count \\
\midrule
RoboUniverse records & 10,807 \\
Development records & 10,307 \\
Held-out records & 500 \\
Potentially overlapping source records & 76 \\
Remaining duplicate records removed & 7 \\
Representative discovery texts & 10,224 \\
Taxonomy-parsed texts & 10,073 \\
Unresolved texts & 151 \\
Identified transition occurrences & 26,528 \\
Distinct signature and object proxies & 977 \\
Discovered specifications & 66 \\
Compiled core skills & 24 \\
\bottomrule
\end{tabular*}
\end{table}

\textbf{Discovery scaling protocol.}
The reported scaling experiment holds the canonical physical taxonomy
and parsing rules fixed. We shuffle the same discovery corpus using
seeds 104729, 130363, and 155921 and count distinct matched specifications
at each cumulative corpus size. All orders traverse the same full
corpus, so their final inventories are identical by construction.
The marginal discovery rate equals the mean increase in distinct
specifications divided by the number of added instructions, multiplied
by 1,000. Table~\ref{tab:scaling_detail} reports the exact counts,
and Fig.~\ref{fig:app_marginal_discovery} visualizes the interval-wise
marginal rates after the first 100 instructions.

\begin{table}[!ht]
\centering
\caption{Discovery scaling across three corpus orderings. The final
column gives mean new specifications per 1,000 additional instructions.}
\label{tab:scaling_detail}
\footnotesize
\setlength{\tabcolsep}{3pt}
\begin{tabular*}{\columnwidth}{@{\extracolsep{\fill}}rrrrrr@{}}
\toprule
Texts & A & B & C & Mean & Rate \\
\midrule
100 & 26 & 28 & 26 & 26.67 & 266.67 \\
200 & 35 & 34 & 31 & 33.33 & 66.67 \\
500 & 46 & 43 & 43 & 44.00 & 35.56 \\
1,000 & 53 & 51 & 51 & 51.67 & 15.33 \\
2,000 & 61 & 57 & 57 & 58.33 & 6.67 \\
5,000 & 65 & 63 & 62 & 63.33 & 1.67 \\
10,224 & 66 & 66 & 66 & 66.00 & 0.51 \\
\bottomrule
\end{tabular*}
\end{table}

\begin{figure}[!ht]
    \centering
    \begin{tikzpicture}
    \begin{loglogaxis}[app plot,width=0.98\columnwidth,height=4.05cm,
        xmin=170,xmax=12500,ymin=0.1,ymax=180,
        xtick={200,500,1000,2000,5000,10224},
        xticklabels={200,500,1k,2k,5k,10.2k},
        ytick={0.1,1,10,100},yticklabels={0.1,1,10,100},
        xlabel={Cumulative instructions},ylabel={New specs. per 1,000},
        ymajorgrids,minor tick num=0]
    \addplot[fill=appLight,draw=none] coordinates {(200,50) (500,30) (1000,14) (2000,6) (5000,1.3333) (10224,0.19142) (10224,0.7657) (5000,2) (2000,8) (1000,16) (500,40) (200,90)} \closedcycle;
    \addplot[appGray,only marks,mark=o,mark size=1.4pt,mark options={fill=white}] coordinates {(200,90) (500,36.667) (1000,14) (2000,8) (5000,1.3333) (10224,0.19142)};
    \addplot[appGray,only marks,mark=square,mark size=1.4pt,mark options={fill=white}] coordinates {(200,60) (500,30) (1000,16) (2000,6) (5000,2) (10224,0.57427)};
    \addplot[appGray,only marks,mark=triangle,mark size=1.4pt,mark options={fill=white}] coordinates {(200,50) (500,40) (1000,16) (2000,6) (5000,1.6667) (10224,0.7657)};
    \addplot[appInk,mark=*,mark size=1.6pt,line width=1.15pt] coordinates {(200,66.667) (500,35.556) (1000,15.333) (2000,6.6667) (5000,1.6667) (10224,0.51046)};
    \node[font=\scriptsize,anchor=south west,text=appInk] at (axis cs:200,66.67) {66.67};
    \node[font=\scriptsize,anchor=south east,text=appInk] at (axis cs:10224,0.51) {0.51};
    \end{loglogaxis}
    \end{tikzpicture}
    \caption{Marginal discovery rate across consecutive corpus intervals.
    Markers show individual orderings, the line their mean, and the shaded
    region their range. Both axes are logarithmic. Each point denotes the
    discovery rate over the interval ending at the indicated corpus size.}
    \label{fig:app_marginal_discovery}
\end{figure}
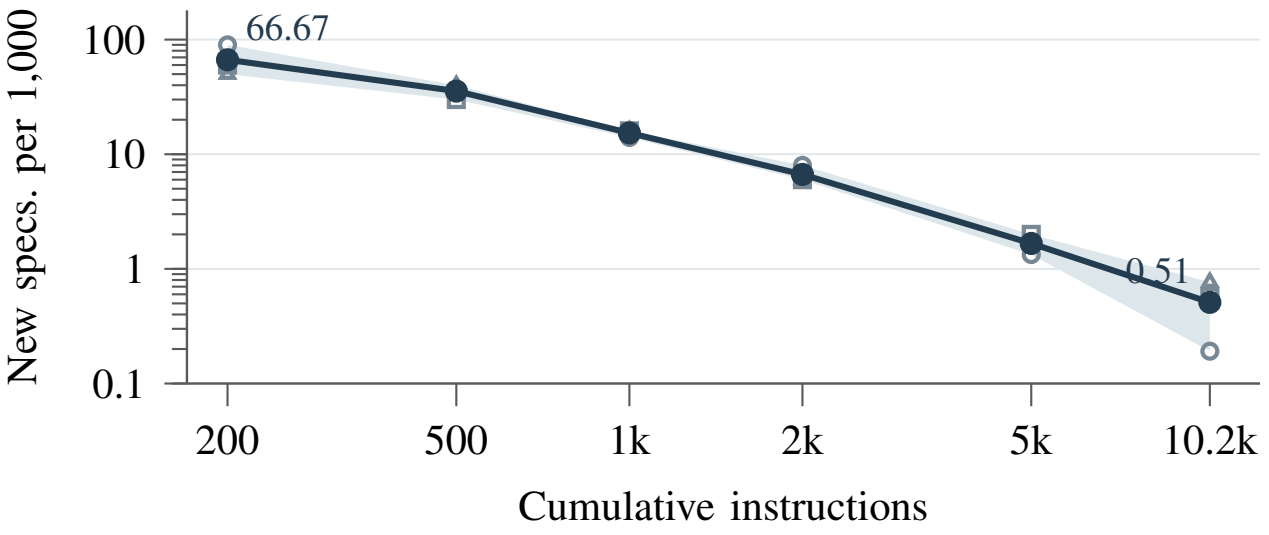

\begin{figure*}[!t]
    \centering
    \begin{tikzpicture}[font=\footnotesize,x=0.38cm,y=0.46cm]
    \foreach \i/\sid in {0/01,1/02,2/03,3/04,4/06,5/07,6/08,7/09,8/10,9/12,10/13,11/14,12/15,13/16,14/17,15/18,16/19,17/20,18/21,19/23,20/24,21/25,22/26,23/27,24/30,25/36,26/38,27/39,28/51,29/53,30/54,31/55,32/56,33/58,34/66}{
        \node[font=\scriptsize,anchor=north,inner sep=0.5pt] at (\i+0.5,-4) {\sid};
    }
    \foreach \j/\bench/\total in {0/Dex-LIBERO-90/9,1/RoboCasa GR-1/5,2/DexJoCo-XHand/16,3/Dex-RoboDojo/27}{
        \node[anchor=east,inner sep=2pt] at (0,-\j-0.5) {\bench};
        \node[anchor=west,inner sep=3pt,text=appInk] at (35,-\j-0.5) {\total};
    }
    \node[font=\scriptsize,anchor=south] at (35.55,0.03) {Count};
    \foreach \i/\j/\col in {0/0/appCellFour,
        0/1/appCellThree,
        0/2/appCellOne,
        0/3/appCellFour,
        1/0/appCellFour,
        1/1/appCellThree,
        1/2/appCellTwo,
        1/3/appCellFour,
        2/0/appCellFour,
        2/1/appCellThree,
        2/2/appCellOne,
        2/3/appCellFour,
        3/0/appCellZero,
        3/1/appCellZero,
        3/2/appCellOne,
        3/3/appCellTwo,
        4/0/appCellOne,
        4/1/appCellTwo,
        4/2/appCellTwo,
        4/3/appCellOne,
        5/0/appCellZero,
        5/1/appCellZero,
        5/2/appCellZero,
        5/3/appCellThree,
        6/0/appCellOne,
        6/1/appCellZero,
        6/2/appCellOne,
        6/3/appCellZero,
        7/0/appCellZero,
        7/1/appCellZero,
        7/2/appCellZero,
        7/3/appCellOne,
        8/0/appCellZero,
        8/1/appCellZero,
        8/2/appCellTwo,
        8/3/appCellTwo,
        9/0/appCellZero,
        9/1/appCellZero,
        9/2/appCellZero,
        9/3/appCellOne,
        10/0/appCellZero,
        10/1/appCellZero,
        10/2/appCellOne,
        10/3/appCellOne,
        11/0/appCellTwo,
        11/1/appCellOne,
        11/2/appCellZero,
        11/3/appCellZero,
        12/0/appCellZero,
        12/1/appCellZero,
        12/2/appCellZero,
        12/3/appCellOne,
        13/0/appCellZero,
        13/1/appCellZero,
        13/2/appCellZero,
        13/3/appCellTwo,
        14/0/appCellTwo,
        14/1/appCellZero,
        14/2/appCellZero,
        14/3/appCellZero,
        15/0/appCellZero,
        15/1/appCellZero,
        15/2/appCellZero,
        15/3/appCellOne,
        16/0/appCellZero,
        16/1/appCellZero,
        16/2/appCellZero,
        16/3/appCellOne,
        17/0/appCellTwo,
        17/1/appCellZero,
        17/2/appCellZero,
        17/3/appCellOne,
        18/0/appCellTwo,
        18/1/appCellZero,
        18/2/appCellZero,
        18/3/appCellOne,
        19/0/appCellZero,
        19/1/appCellZero,
        19/2/appCellZero,
        19/3/appCellOne,
        20/0/appCellZero,
        20/1/appCellZero,
        20/2/appCellTwo,
        20/3/appCellZero,
        21/0/appCellZero,
        21/1/appCellZero,
        21/2/appCellZero,
        21/3/appCellOne,
        22/0/appCellZero,
        22/1/appCellZero,
        22/2/appCellOne,
        22/3/appCellZero,
        23/0/appCellZero,
        23/1/appCellZero,
        23/2/appCellTwo,
        23/3/appCellZero,
        24/0/appCellZero,
        24/1/appCellZero,
        24/2/appCellOne,
        24/3/appCellTwo,
        25/0/appCellZero,
        25/1/appCellZero,
        25/2/appCellZero,
        25/3/appCellOne,
        26/0/appCellZero,
        26/1/appCellZero,
        26/2/appCellTwo,
        26/3/appCellThree,
        27/0/appCellZero,
        27/1/appCellZero,
        27/2/appCellZero,
        27/3/appCellOne,
        28/0/appCellZero,
        28/1/appCellZero,
        28/2/appCellZero,
        28/3/appCellOne,
        29/0/appCellZero,
        29/1/appCellZero,
        29/2/appCellZero,
        29/3/appCellTwo,
        30/0/appCellZero,
        30/1/appCellZero,
        30/2/appCellTwo,
        30/3/appCellZero,
        31/0/appCellZero,
        31/1/appCellZero,
        31/2/appCellOne,
        31/3/appCellZero,
        32/0/appCellZero,
        32/1/appCellZero,
        32/2/appCellZero,
        32/3/appCellOne,
        33/0/appCellZero,
        33/1/appCellZero,
        33/2/appCellZero,
        33/3/appCellOne,
        34/0/appCellZero,
        34/1/appCellZero,
        34/2/appCellOne,
        34/3/appCellOne}{
        \fill[\col] (\i,-\j) rectangle ++(1,-1);
        \draw[white,line width=0.35pt] (\i,-\j) rectangle ++(1,-1);
    }
    \node[anchor=north] at (17.5,-4.75) {Canonical specification ID};
    \node[anchor=east] at (11,-6.15) {Matched steps:};
    \foreach \x/\col/\txt in {12/appCellZero/0,16/appCellOne/1--2,20/appCellTwo/3--9,24/appCellThree/10--29,29/appCellFour/30+}{
        \fill[\col] (\x,-5.86) rectangle ++(0.65,-0.58);
        \node[anchor=west,inner sep=2pt,font=\scriptsize] at (\x+0.65,-6.15) {\txt};
    }
    \end{tikzpicture}
    \caption{Cross-benchmark structural matching for the 66 canonical specifications.
    For readability, the matrix displays the 35 specifications with at least
    one match and omits 31 all-zero columns. Colors encode matched steps
    in offline candidate plans. The rightmost column counts matched
    specifications per benchmark. IDs follow Table~\ref{tab:skill_inventory}.
    The matrix describes structural compatibility, not runtime skill calls.}
    \label{fig:app_structural_matrix}
\end{figure*}
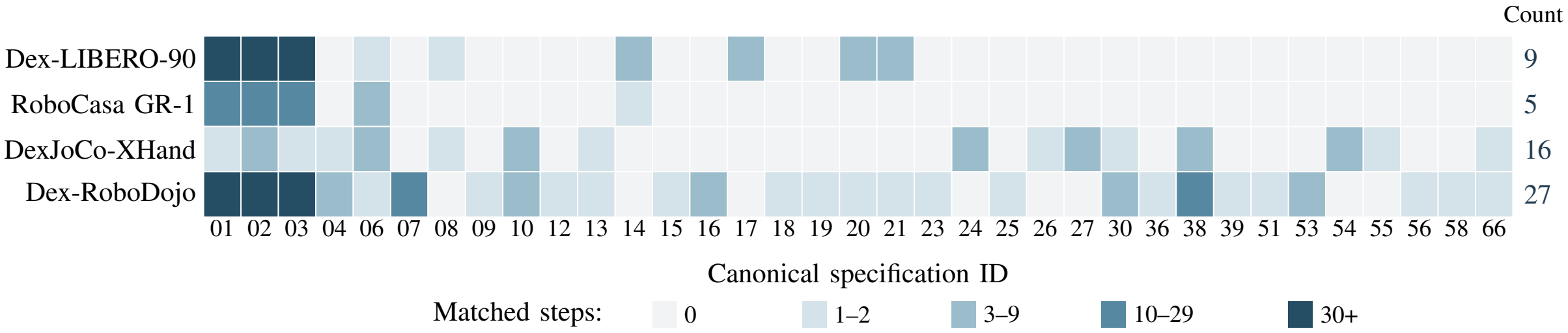

\section{Structural Coverage and Skill Reuse}
\label{app:coverage}

\begin{figure*}[!t]
    \centering
    \begin{tikzpicture}[font=\footnotesize,x=1cm,y=0.61cm]
    \node[anchor=west] at (0,0.52) {(a) Distinct skills};
    \node[anchor=west] at (7.4,0.52) {(b) Zero-shot success};
    \foreach \x/\lab in {0/0,1.7/10,3.4/20,5.1/30}{
        \draw[appGrid,line width=0.35pt] (\x,0) -- (\x,-5);
        \node[anchor=north,inner sep=2pt] at (\x,-5) {\lab};
    }
    \foreach \x/\lab in {7.4/0,8.7/25,10/50,11.3/75,12.6/100}{
        \draw[appGrid,line width=0.35pt] (\x,0) -- (\x,-5);
        \node[anchor=north,inner sep=2pt] at (\x,-5) {\lab};
    }
    \foreach \y/\bench/\u/\s in {-0.5/Dex-LIBERO-90/7/9,-1.5/RoboCasa GR-1/4/5,-3/DexJoCo-XHand/8/16,-4.5/Dex-RoboDojo/11/27}{
        \node[anchor=east,inner sep=3pt] at (0,\y) {\bench};
        \draw[appLight,line width=1.4pt] (\u*0.17,\y) -- (\s*0.17,\y);
        \fill[appBlue] (\u*0.17,\y) circle (2.1pt);
        \draw[appGray,fill=white,line width=0.8pt] (\s*0.17,\y) circle (2.1pt);
        \node[anchor=east,text=appBlue,inner sep=3pt] at (\u*0.17,\y) {\u};
        \node[anchor=west,text=appGray,inner sep=3pt] at (\s*0.17,\y) {\s};
    }
    \foreach \y/\v in {-0.5/70.0,-1.5/71.9,-2.65/61.7,-3.35/62.0,-4.5/41.9}{
        \draw[appBlue,line width=1pt] (7.4,\y) -- (7.4+\v*0.052,\y);
        \fill[appBlue] (7.4+\v*0.052,\y) circle (2.1pt);
        \node[anchor=west,inner sep=3pt,text=appInk] at (7.4+\v*0.052,\y) {\v};
    }
    \node[anchor=east,font=\scriptsize] at (7.4,-2.65) {Single};
    \node[anchor=east,font=\scriptsize] at (7.4,-3.35) {Bimanual};
    \draw[black!65,line width=0.45pt] (0,-5) -- (5.1,-5);
    \draw[black!65,line width=0.45pt] (7.4,-5) -- (12.6,-5);
    \node[anchor=north] at (10,-5.65) {Success rate (\%)};
    \fill[appBlue] (0.05,-6) circle (2.1pt);
    \node[anchor=west,inner sep=3pt] at (0.05,-6) {Runtime skills};
    \draw[appGray,fill=white,line width=0.8pt] (2.8,-6) circle (2.1pt);
    \node[anchor=west,inner sep=3pt] at (2.8,-6) {Structural matches};
    \end{tikzpicture}
    \caption{Compactness of observed zero-shot execution. Panel a compares
    the number of distinct specifications matched in the offline catalog
    analysis with the number of compiled skills actually invoked at runtime.
    These counts are obtained under different decompositions and do not imply
    a one-to-one correspondence. Panel b reports execution success rates.
    The eight DexJoCo-XHand skills are counted jointly across both hand settings.}
    \label{fig:app_runtime_compactness}
\end{figure*}
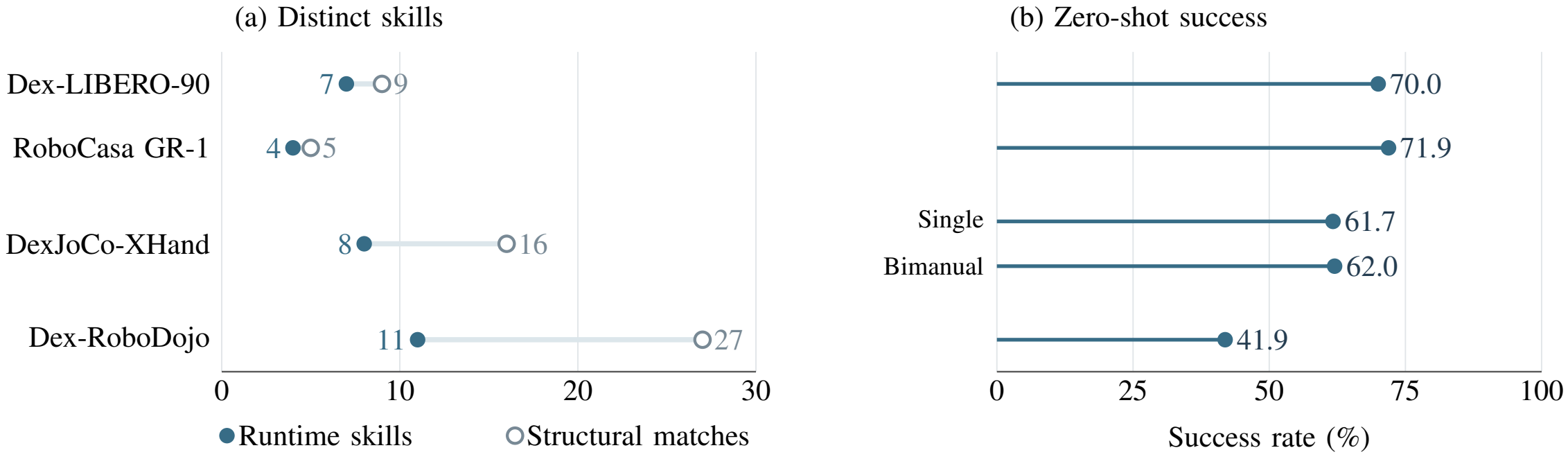

\textbf{Coverage definitions.}
Structural task matching requires that every step of a candidate plan
match a canonical specification. Tasks containing unknown steps remain
in the task denominator. Transition coverage is computed over identified
steps only. Table~\ref{tab:coverage_detail} reports the four complete
benchmark catalogs, which need not coincide with their execution
subsets. The counts refer to structural matching against the 66
discovered specifications rather than actual runtime invocations or
execution success. Because the candidate-plan matcher and the runtime
agent can select different physical decompositions, the corresponding
counts need not coincide. Figure~\ref{fig:app_structural_matrix}
shows the shared and benchmark-specific structural matches.
Figure~\ref{fig:app_runtime_compactness} compares the structural counts
with observed runtime skill usage and execution success.

\begin{table}[!ht]
\centering
\caption{Structural matching across four task catalogs.}
\label{tab:coverage_detail}
\footnotesize
\setlength{\tabcolsep}{2pt}
\begin{tabular*}{\columnwidth}{@{\extracolsep{\fill}}lrrr@{}}
\toprule
Benchmark & Tasks & Transitions & Specs. \\
\midrule
Dex-LIBERO-90 & 90/90 & 260/260 & 9 \\
RoboCasa GR-1 & 24/24 & 78/78 & 5 \\
DexJoCo-XHand & 7/11 & 43/48 & 16 \\
Dex-RoboDojo & 33/42 & 248/263 & 27 \\
\midrule
All & 154/167 & 629/649 & 35 \\
\bottomrule
\end{tabular*}
\end{table}

\textbf{Frequency-ranked source concentration.}
The specifications are ordered by decreasing discovery-corpus frequency,
with ties broken by original skill ID. Table~\ref{tab:nested_coverage}
reports the exact cumulative source counts and coverage of the 649
identified evaluation steps, derived from the four columns of the skill
inventory. These values characterize frequency concentration and do not
assume that the highest-frequency subset is optimal for task coverage or
execution success.

\begin{table}[!ht]
\centering
\caption{Cumulative source occurrences and four-catalog transition coverage by frequency rank.}
\label{tab:nested_coverage}
\footnotesize
\begin{tabular*}{\columnwidth}{@{\extracolsep{\fill}}rrrr@{}}
\toprule
Specs. & Occurrences & Source (\%) & Eval. (\%) \\
\midrule
1 & 7,395 & 27.88 & 27.43 \\
2 & 14,469 & 54.54 & 54.85 \\
3 & 20,724 & 78.12 & 75.96 \\
5 & 21,959 & 82.78 & 76.89 \\
10 & 23,844 & 89.88 & 82.90 \\
15 & 24,788 & 93.44 & 85.36 \\
20 & 25,344 & 95.54 & 87.83 \\
30 & 25,986 & 97.96 & 91.68 \\
31 & 26,032 & 98.13 & 91.68 \\
40 & 26,333 & 99.26 & 94.61 \\
45 & 26,427 & 99.62 & 94.61 \\
50 & 26,478 & 99.81 & 94.61 \\
60 & 26,522 & 99.98 & 96.61 \\
66 & 26,528 & 100.00 & 96.92 \\
\bottomrule
\end{tabular*}
\end{table}

\begin{table}[!ht]
\centering
\caption{First frequency rank reaching each task coverage threshold in
four catalogs. A dash denotes an unreached threshold.}
\footnotesize
\begin{tabular*}{\columnwidth}{@{\extracolsep{\fill}}lrrrr@{}}
\toprule
Benchmark & 80\% & 90\% & 95\% & 99\% \\
\midrule
Dex-LIBERO-90 & 14 & 17 & 20 & 21 \\
RoboCasa GR-1 & 6 & 6 & 14 & 14 \\
DexJoCo-XHand & -- & -- & -- & -- \\
Dex-RoboDojo & -- & -- & -- & -- \\
\bottomrule
\end{tabular*}
\end{table}

\section{Benchmark Protocols and Detailed Results}
\label{app:benchmarks}

\textbf{Contextual baselines.}
Table~\ref{tab:existing_benchmark} lists internal comparison methods
and published contextual references. Our unified-library results are
reported separately in Table~\ref{tab:benchmarks_transfer}.

\begin{table}[!ht]
\centering
\caption{Internal comparisons and published contextual baselines.}
\label{tab:existing_benchmark}
\footnotesize
\setlength{\tabcolsep}{2pt}
\begin{tabular*}{\columnwidth}{@{\extracolsep{\fill}}llr@{}}
\toprule
Benchmark & Method & SR (\%) \\
\midrule
Dex-LIBERO-90 & One-shot code & 6.7 \\
LIBERO-90 & $\pi_0$ + PLD & 24.4 \\
\midrule
RoboCasa GR-1 & Direct URDF & 39.8 \\
& Fast-WAM & 54.9 \\
& Joint-WAM & 55.0 \\
& Elastic-WAM & 57.4 \\
\midrule
DexJoCo & ACT & 22.7 \\
& DP-C & 28.4 \\
& GR00T N1.5 & 30.5 \\
& $\pi_{0.5}$ & 40.3 \\
& PyRUA-Dex, per-task & 81.0 \\
\bottomrule
\end{tabular*}
\par\smallskip
\parbox{\columnwidth}{\scriptsize Contextual references from
\citep{black2025pi0,pld,elastic_wam,ruan2026pyruadex,wang2026dexjoco}.
The one-shot code and Direct URDF rows are internal comparisons.
Published LIBERO and DexJoCo configurations differ from our
XHand-equipped setups.}
\end{table}

\textbf{Unified evaluation protocol.}
The four benchmarks use the same frozen 24-skill library and a fixed,
task-independent execution backend per embodiment. At runtime the VLM
and agent may recognize objects, bind parameters, allocate hand roles,
plan skill sequences, call existing tools, and replan from observations.
The skill programs and contact skeletons remain unchanged, and no new
control code, task-specific training, or demonstration is permitted.
Dex-LIBERO-90 runs five trials on each of 90 tasks, and RoboCasa GR-1
runs 20 trials on each of 24 tasks. DexJoCo-XHand runs ten trials on each of
six single-hand and five bimanual tasks. RoboCasa GR-1 uses its native
Fourier dexterous hands. Dex-RoboDojo uses XHand and runs 420 trials
across 42 tasks. Of these trials, 176 succeed, yielding a 41.9\% SR.
Published contextual references in Table~\ref{tab:existing_benchmark}
use their original protocols.

\textbf{Runtime skill usage.}
For benchmark $b$, let $\mathcal{U}_b$ denote the union of distinct
compiled skill IDs invoked across evaluation trajectories. Repeated
calls, parameter changes, and hand-role assignments do not increase
$|\mathcal{U}_b|$. DexJoCo-XHand usage is aggregated across single-hand and
bimanual tasks. Figure~\ref{fig:app_runtime_compactness} compares these
observed counts with offline structural matches and reports the
corresponding zero-shot success rates.

\begin{figure*}[!t]
    \centering
    \includegraphics[width=\textwidth]{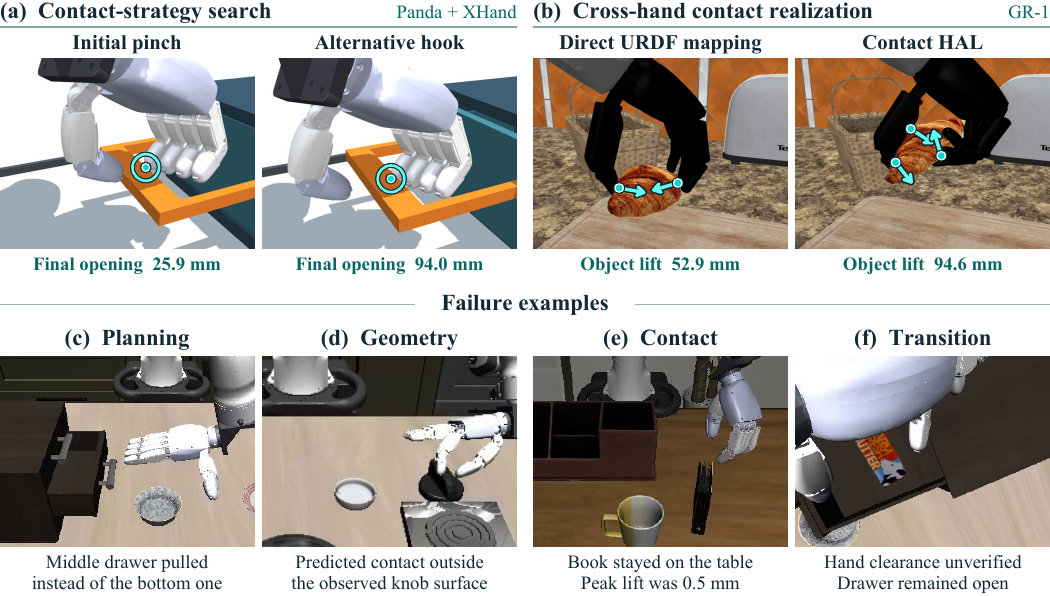}
    \caption{Qualitative analysis of DexRUA-Zero.
    (a) Contact-strategy search.
    (b) Cross-hand contact realization.
    (c--f) Representative failures in planning, geometric
    grounding, contact realization, and inter-skill transitions.}
    \label{fig:app_qualitative_gallery}
\end{figure*}

\section{Compilation Cost and Knowledge Accumulation}
\label{app:accumulation}

\textbf{Amortized compilation.}
On the 40-task Dex-LIBERO-90 subset shown in Fig.~\ref{fig:amortization},
task-specific compilation takes 968 revision rounds for 65.0\% SR, while
shared-basis compilation takes 414 rounds for 63.0\% SR. Relative
reductions in simulation rollouts, tokens, and wall-clock time are
54.5\%, 41.9\%, and 42.7\%, inclusive of all failed attempts.

\begin{figure}[!ht]
    \centering
    \begin{tikzpicture}[font=\footnotesize,x=0.0042cm,y=0.74cm]
    \foreach \x in {0,400,800,1200}{
        \draw[appGrid,line width=0.35pt] (\x,0) -- (\x,-3);
        \node[anchor=north,inner sep=2pt] at (\x,-3) {\x};
    }
    \foreach \y/\lab/\p/\n/\total/\sr in {-0.5/Task-specific/0/1043/1043/65.5,-1.5/Full basis/0/1087/1087/63.0,-2.5/Incremental/427/538/965/62.5}{
        \node[anchor=east,inner sep=3pt] at (0,\y) {\lab};
        \fill[appLight] (0,\y-0.23) rectangle (\p,\y+0.23);
        \fill[appBlue] (\p,\y-0.23) rectangle (\p+\n,\y+0.23);
        \node[text=white,font=\scriptsize] at (\p+\n/2,\y) {\n};
        \ifnum\p>0\relax
            \node[text=appInk,font=\scriptsize] at (\p/2,\y) {\p};
            \node[anchor=west,inner sep=2pt,font=\scriptsize] at (\total,\y) {\total};
        \fi
        \node[anchor=west,inner sep=2pt,font=\scriptsize] at (1260,\y) {\sr\%};
    }
    \node[anchor=south west,font=\scriptsize,inner sep=2pt] at (1260,0) {SR};
    \draw[black!65,line width=0.45pt] (0,-3) -- (1200,-3);
    \node[anchor=north] at (600,-3.45) {Compilation revision rounds};
    \fill[appLight] (0,-4.67) rectangle ++(90,0.34);
    \node[anchor=west,inner sep=2pt] at (90,-4.5) {Prior};
    \fill[appBlue] (630,-4.67) rectangle ++(90,0.34);
    \node[anchor=west,inner sep=2pt] at (720,-4.5) {New};
    \end{tikzpicture}
    \caption{Incremental versus independent physical compilation on the
    multi-domain 40-task panel. The stacked bar separates previously
    incurred compilation rounds from newly incurred rounds. SR denotes
    execution success under each strategy.}
    \label{fig:app_incremental_cost}
\end{figure}
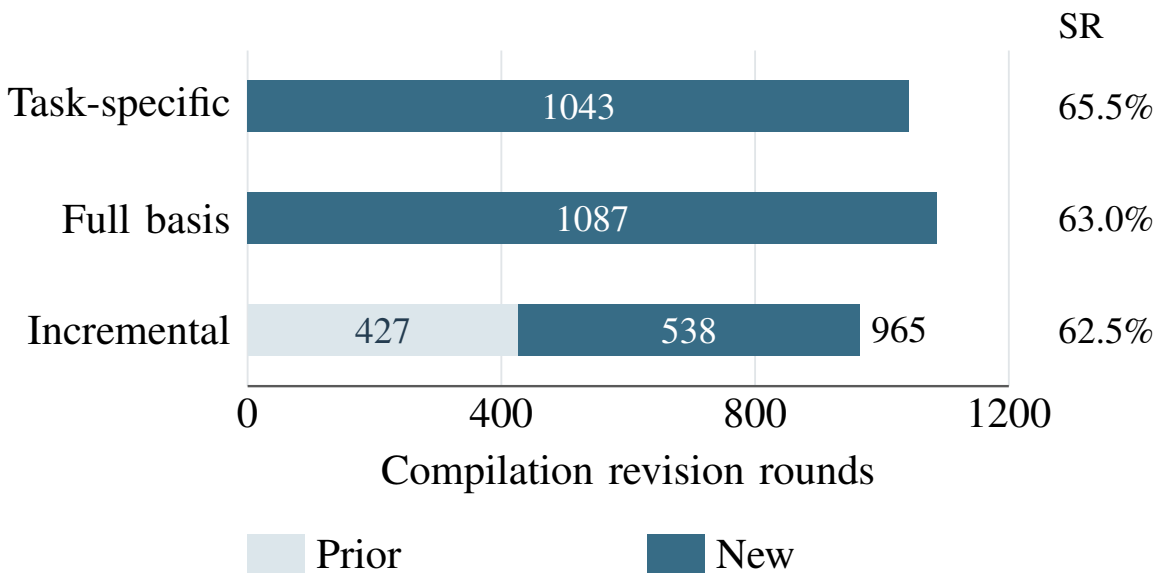

\textbf{Incremental discovery and compilation.}
As the discovery corpus grows from 1,000 to 2,000, 2,000 to 5,000, and
5,000 to 10,224 texts, 99.59\%, 99.90\%, and 99.98\% of newly parsed
transition occurrences match existing candidate specifications.
Table~\ref{tab:incremental_compilation} compares task-specific
compilation, full-basis compilation from scratch, and incremental
extension on a separate multi-domain 40-task evaluation panel across 200
trials per strategy. Because full-basis compilation covers skills beyond
this single 40-task panel, its upfront cost of 1,087 rounds slightly
exceeds the 1,043 rounds required for task-specific synthesis before
amortizing across larger task sets. Incremental compilation requires
538 new rounds compared with 1,087 for full-basis compilation from
scratch, a reduction of 50.5\% in fresh revision rounds. Its fresh
simulation rollout cost is 54.8\% of the full-basis rollout cost. Retention
checks on a fixed earlier-stage task panel measure a minor SR shift of
1.5 percentage points after library expansion, isolating retrieval growth
from skill code stability. Figure~\ref{fig:app_incremental_cost}
visualizes the prior and additional compilation costs.

\begin{table}[!ht]
\centering
\caption{Incremental compilation cost and execution success across 200
evaluation trials per strategy on the multi-domain 40-task panel.}
\label{tab:incremental_compilation}
\footnotesize
\setlength{\tabcolsep}{2pt}
\begin{tabular*}{\columnwidth}{@{\extracolsep{\fill}}lrrrr@{}}
\toprule
Strategy & Prior & New & Total & SR (\%) \\
\midrule
Task-specific & 0 & 1043 & 1043 & 65.5 \\
Full basis & 0 & 1087 & 1087 & 63.0 \\
Incremental & 427 & 538 & 965 & 62.5 \\
\bottomrule
\end{tabular*}
\end{table}

\section{Additional Ablations and Failure Analysis}
\label{app:ablation}

\textbf{Static code audit.}
The 24 compiled skills are implemented as modular programs with shared
grasp and motion utilities and transition-specific helper modules. The
registry contains 164 program paths and 101 content-distinct files.
Static AST analysis records 7,123 statement lines, 1,415 conditional
branches, 262 function definitions, and a complexity-proxy sum of
3,077.

\textbf{Contact guidance and cross-embodiment transfer.}
The four-skill, three-repeat compilation ablation evaluates
\texttt{Pick}, \texttt{Drawer Open}, \texttt{Hinge Open}, and
\texttt{Knob Turn}, summarized in Table~\ref{tab:compilation_efficiency}.
On 4,464 held-out scenes using identical T(R,O) Grasp++ proposals and a
two-attempt budget, the compiled \texttt{Pick} skill raises SR from
60.04\% to 91.55\% over fixed control. In the GR-1 transfer ablation
across 480 trials, direct URDF mapping succeeds in 191 trials for
39.8\% overall success. Contact HAL succeeds in 345 trials for 71.9\%
overall success, with the largest improvements observed on articulated
manipulation tasks where preserving opposing contact normals prevents slip.

\begin{figure}[!ht]
    \centering
    \begin{tikzpicture}
    \begin{axis}[
        app plot,width=0.96\columnwidth,height=3.4cm,
        ybar, bar width=16pt, ymin=0, ymax=32,
        symbolic x coords={Sequence,+ Geometry,+ Contacts},
        xtick=data, ytick={0,10,20,30},
        ylabel={Recovered episodes / 40},
        nodes near coords,
        every node near coord/.append style={font=\scriptsize},
        label style={font=\scriptsize}, tick label style={font=\scriptsize},
        enlarge x limits=0.25, grid=major, grid style={gray!18}]
    \addplot[fill=appBlue,draw=none] coordinates{
        (Sequence,7)(+ Geometry,15)(+ Contacts,25)};
    \end{axis}
    \end{tikzpicture}
    \caption{Cumulative oracle failure diagnosis across 40 representative
    failed episodes. Ground-truth skill sequence, geometry, and contact
    targets recover 7, 15, and 25 episodes, respectively.}
    \label{fig:failure_diagnosis}
\end{figure}
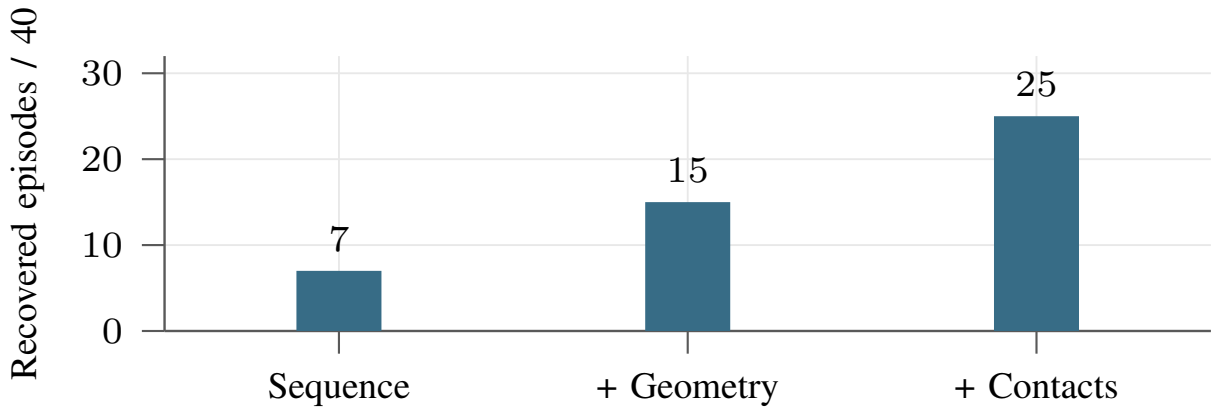

\textbf{Failure diagnosis.}
To localize remaining execution errors, a cumulative oracle protocol
replays 40 representative failed episodes from the unified-library
evaluation under identical scenes and seeds. Successively supplying the
ground-truth skill sequence, ground-truth scene geometry, and valid
contact targets recovers 7/40, 15/40, and 25/40 episodes, respectively,
as plotted in Fig.~\ref{fig:failure_diagnosis}. Unmodified replays
confirm zero spontaneous recovery. Planning errors account for 17.5\% of
failures, geometric grounding accounts for an additional 20.0\%, and
contact realization accounts for 25.0\%, indicating that physical
grounding and contact execution are major failure sources within this
replay panel. The remaining 15 of 40 episodes, or 37.5\%, remain
unresolved after all three oracle interventions.
Figure~\ref{fig:app_qualitative_gallery} illustrates
the contact comparisons and representative execution failures.

\section{Implementation and Hardware Protocols}
\label{app:implementation}
Offline compilation runs 30 to 100 training scenes, 20 validation scenes,
a cap of 40 feedback-guided revision rounds, and a 90\% acceptance
threshold. One round corresponds to one feedback-guided revision and
validation cycle, and one rollout corresponds to one simulation trial.
Hardware perception uses three calibrated RealSense D435i cameras feeding
the RGB-D pipeline described in Section~\ref{sec:setup}.

The physical xArm7 and XHand evaluation tests \texttt{Pick},
\texttt{Drawer Open}, \texttt{Drawer Close}, \texttt{Hinge Open}, and
\texttt{Hinge Close} with ten randomized trials per skill across three
rigid objects, one drawer, and one hinged door. Rigid-object poses vary
by $\pm50$\,mm in translation and $\pm30^\circ$ in yaw.
Articulated-object poses vary by $\pm30$\,mm and $\pm15^\circ$ yaw.
Closing trials start between 60\% and 100\% of drawer travel or between
$45^\circ$ and $90^\circ$ for revolute joints. The five simulation-compiled
skills achieve 43/50 successful executions without hardware
demonstrations, teleoperation, or code edits.

\end{document}